\documentclass[10pt,letterpaper]{article}
\PassOptionsToPackage{table}{xcolor}

\usepackage{arxiv}
\usepackage[dvipsnames]{xcolor}
\usepackage{graphicx}
\usepackage{amsmath,amssymb}
\usepackage{booktabs}
\usepackage{xspace}
\usepackage[numbers,sort&compress]{natbib}
\usepackage[format=plain,labelformat=simple,labelsep=period,font=small,compatibility=false]{caption}
\usepackage[font=footnotesize,skip=3pt,subrefformat=parens]{subcaption}
\usepackage[hyphens]{url}
\usepackage[shortlabels,inline]{enumitem}
\usepackage{placeins}
\usepackage{float}
\usepackage{dblfloatfix}
\usepackage{multirow}

\definecolor{gapblue}{HTML}{D5E1F3}
\definecolor{gapgreen}{HTML}{DDECCD}
\definecolor{gapgray}{HTML}{ECECEC}

\usepackage[breakable]{tcolorbox}

\renewenvironment{abstract}{%
  \par\centerline{\large\bfseries\scshape Abstract}%
  \vspace{0.35em}\small\noindent\ignorespaces
}{%
  \par\normalsize
}
\definecolor{cvprblue}{rgb}{0.21,0.49,0.74}
\usepackage[breaklinks,colorlinks,allcolors=cvprblue]{hyperref}
\usepackage{cleveref}

\title{MedKAD: Knowledge-Aligned On-Policy Distillation for Medical Visual Question Answering}

\author{
Yunhang Qian$^{1}$ \quad
Bo Yin$^{2}$ \quad
Huang Fengrui$^{2}$ \quad
Haozhen Gong$^{2}$ \quad
Xiaobin Hu$^{2}$\\[0.5em]
$^{1}$Nanyang Technological University \quad
$^{2}$National University of Singapore
}

\begin{document}

\twocolumn[
\begin{center}
\rule{\textwidth}{2.8pt}

\vspace{1.1em}

{\Large\fontseries{b}\selectfont\boldmath MedKAD: Knowledge-Aligned On-Policy Distillation for Medical Visual Question Answering\par}

\vspace{1.1em}
\rule{\textwidth}{1.0pt}

\vspace{1.2em}

{\normalsize\fontseries{b}\selectfont\boldmath
Yunhang Qian$^{1}$ \quad
Bo Yin$^{2}$ \quad
Huang Fengrui$^{2}$ \quad
Haozhen Gong$^{2}$ \quad
Xiaobin Hu$^{2}$\par
}

\vspace{0.8em}

{\small
$^{1}$Nanyang Technological University \quad
$^{2}$National University of Singapore\par
}
\end{center}

\vspace{4em}
]
\begin{abstract}
On-policy distillation (OPD) transfers model capabilities through token-level teacher supervision on student-generated responses. In medical visual question answering, however, providing the teacher with a ground-truth answer does not guarantee a correct medical explanation, and medically flawed reasoning may still be passed to the student through distillation. We refer to this problem as the ``medical grounding gap in distillation''. To address it, we supplement an answer-conditioned teacher with question-relevant medical knowledge and analyze its effect on teacher predictions. We find that medical knowledge affects teacher predictions disproportionately at a subset of positions, but substantial prediction changes need not provide a useful learning direction. Positions with high medical-knowledge alignment carry more consequential distillation signals than positions with large prediction shifts. Building on this finding, we propose \textbf{MedKAD}, which uses positive alignment between knowledge-induced prediction shifts and the student's learning direction to identify knowledge support consistent with the student's learning objective. MedKAD assigns additional distillation weight to these positions while retaining uniform supervision across all positions. Experiments on OmniMedVQA across eight imaging modalities, five question types, and three Qwen3-VL teacher--student configurations show that MedKAD consistently outperforms standard OPD. The mean accuracy across eight modalities improves by more than 10 percentage points in each configuration, demonstrating broad applicability and consistent performance advantages across medical tasks and model scales. Our code and data are available at \url{https://github.com/yunhang8658/MedKAD}.
\end{abstract}

\section{Introduction}
\label{sec:intro}

\begin{figure}[t]
    \centering
    \includegraphics[width=\columnwidth,pagebox=cropbox]{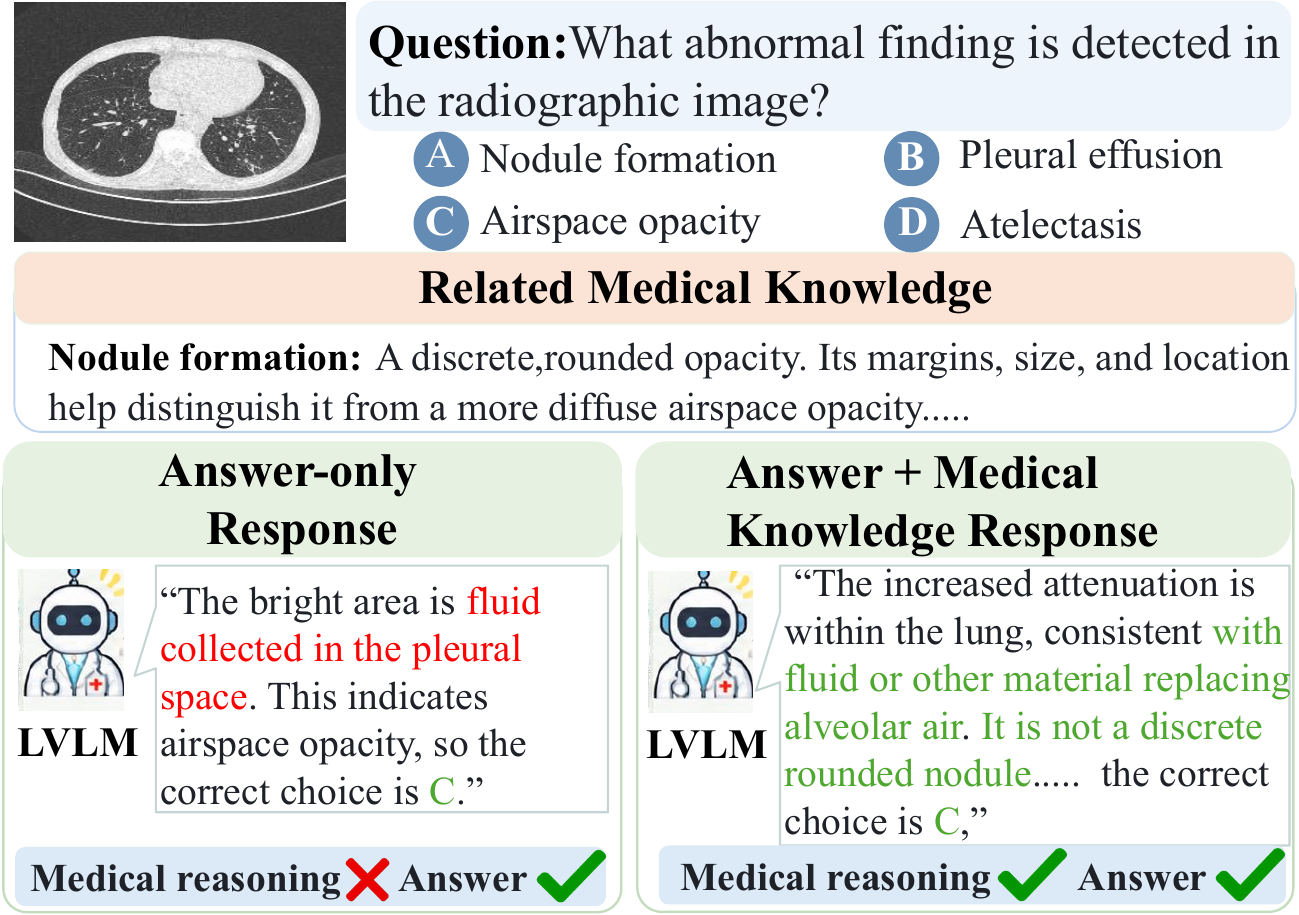}
    \captionsetup{font=footnotesize,skip=2pt}
    \caption{A CT example contrasting flawed answer-only reasoning with knowledge-grounded reasoning for the same correct answer.}
    \label{fig:knowledge_motivation}
\end{figure}

\begin{figure*}[!t]
    \centering
    \includegraphics[width=\textwidth,pagebox=cropbox]{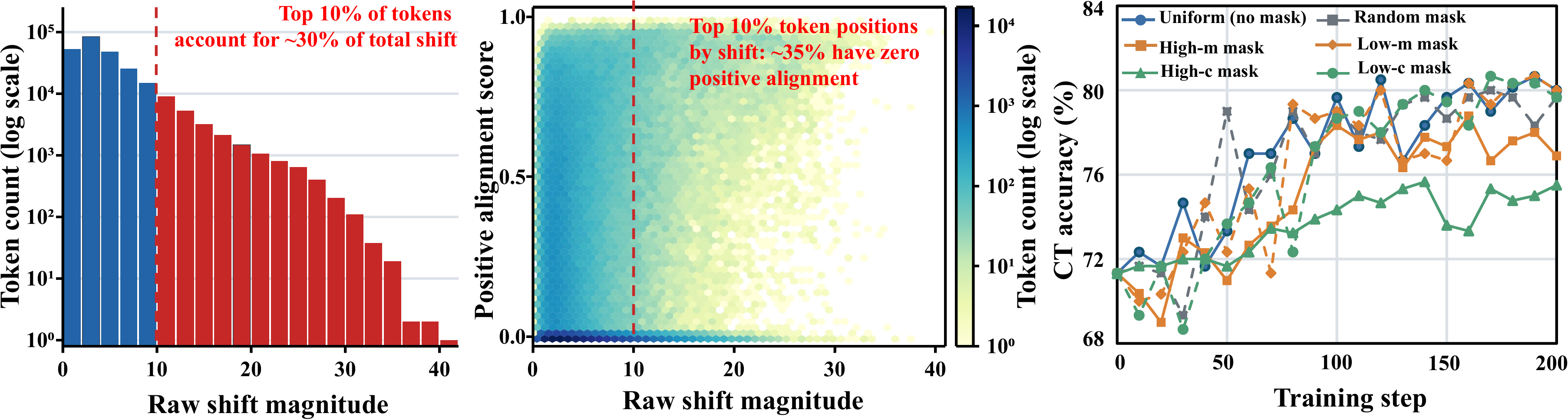}
    \captionsetup{skip=2pt}
    \caption{Motivating observations. \textbf{Left:} Distribution of knowledge-induced prediction shifts. \textbf{Middle:} Shift magnitude versus positive alignment. \textbf{Right:} CT accuracy under different 10\% token-masking strategies and an unmasked baseline.}
    \label{fig:prediction_analysis}
\end{figure*}

In on-policy distillation (OPD), the student matches the teacher's predictive distributions on its own generated responses~\cite{hsieh2023distilling,jin2026entropy,sanh2019distilbert,qian2026med,hu2026landscape,qian2026medmaslab,li2026rethinking,fu2026revisiting,yu2026emambair,yu2026semantic}. Prior work strengthens this supervision by providing the teacher with privileged information, such as ground-truth answers~\cite{zhao2026self,yu2026dopd,yuan2026vision,xu2026deepseek,cheng2026omniopsd,zhu2026rp,jiang2026rs,tian2026should,yu2026instruct,zhang2026does}. In medical visual question answering, however, a ground-truth answer specifies only the final judgment and does not ensure that the teacher's interpretation of imaging findings or medical reasoning is correct~\cite{yee2024dissociation,martinelli2026audit,turpin2023language,lanham2023measuring,chen2025reasoning}. Figure~\ref{fig:knowledge_motivation} illustrates this issue with a chest CT question. The answer-conditioned teacher incorrectly interprets the imaging findings as pleural fluid, yet still selects the correct answer, ``airspace opacity''. Given both the answer and relevant medical knowledge, the teacher instead explains the same answer using characteristics of the pulmonary opacity consistent with that knowledge. A correct answer therefore does not imply reliable teacher reasoning. An answer-conditioned teacher may reach the correct conclusion while passing a medically flawed reasoning chain to the student. We refer to this problem as the ``medical grounding gap in distillation''.

To reduce the risk of transferring flawed reasoning through distillation, prior work has improved the reliability of distillation supervision along three directions. \textbf{(a) Sample filtering:} distill-SFT and TGOPD select supervision based on answer correctness or question-level teacher reliability, but a teacher retained by such filtering may still misinterpret imaging findings~\cite{martinelli2026audit,zhang2026verify}. \textbf{(b) Content enrichment:} SCOTT, MedThink, and Step-CoT provide reasoning processes for models to learn from, but the presence of a reasoning process alone does not establish the correctness of the medical explanations it contains~\cite{wang2023scott,gai2024medthink,fan2026step}. \textbf{(c) Position selection:} SA-OPD and ACPD filter or repair local supervision, but selecting local signals cannot replace examining the teacher's medical interpretation~\cite{jiang2026teachers,wang2026diagnosing}. Overall, these methods improve distillation supervision at the sample, content, and position levels, but do not directly examine whether an answer-conditioned teacher's predictions on student-generated prefixes are supported by relevant medical knowledge.

To examine how medical knowledge affects distillation supervision, we compare predictions from the same teacher on identical student-generated prefixes under answer-only and answer-plus-knowledge conditions. Knowledge-induced prediction shifts are long-tailed, but larger shifts do not necessarily align with the student's learning direction (\cref{fig:prediction_analysis}, left and middle). A masking study further shows that removing highly aligned positions causes a larger accuracy drop than removing high-shift positions, whereas random masking or masking low-scoring positions has a smaller effect (\cref{fig:prediction_analysis}, right). These findings suggest that shift magnitude alone is insufficient to identify consequential distillation signals, while directional alignment provides a more targeted basis for weighting them.

Building on these findings, we propose MedKAD, which uses directional alignment to assess whether teacher supervision at each generation position is supported by medical knowledge. The same frozen teacher scores student-generated prefixes under answer-only and answer-plus-medical-knowledge conditions. The difference between these predictions captures the effect of added knowledge at each position. We compare this difference with the prediction adjustment needed for the student to approach the knowledge-conditioned teacher. Positively aligned positions receive additional distillation weight, while all positions retain uniform supervision from the knowledge-conditioned teacher. We evaluate MedKAD on OmniMedVQA~\cite{hu2024omnimedvqa} across eight imaging modalities, five question types, and three Qwen3-VL teacher--student configurations~\cite{bai2025qwen3}. MedKAD achieves higher answer accuracy than standard OPD on every modality and question type, with consistent gains across model configurations. Knowledge-conditioned teacher supervision and directional alignment weighting together improve distillation for medical visual question answering.
Our contributions are:
\begin{itemize}
    \item We identify the ``medical grounding gap in distillation'': even when an answer-conditioned teacher gives the correct answer, its reasoning may contain medical errors, putting the student at risk of learning from flawed supervision. We further show that medical knowledge affects generation positions unevenly, and that directional alignment better identifies supervision consequential to student learning than prediction-shift magnitude alone.

    \item We propose MedKAD, which allocates additional distillation weight through positive alignment between the medical knowledge and learning directions, while retaining uniform supervision across all generation positions.

    \item We evaluate MedKAD on OmniMedVQA across eight imaging modalities, five question types, and three teacher--student configurations, demonstrating broad applicability and consistent performance advantages across medical tasks and model scales.
\end{itemize}

\begin{figure*}[t]
    \centering
    \includegraphics[width=0.92\textwidth]{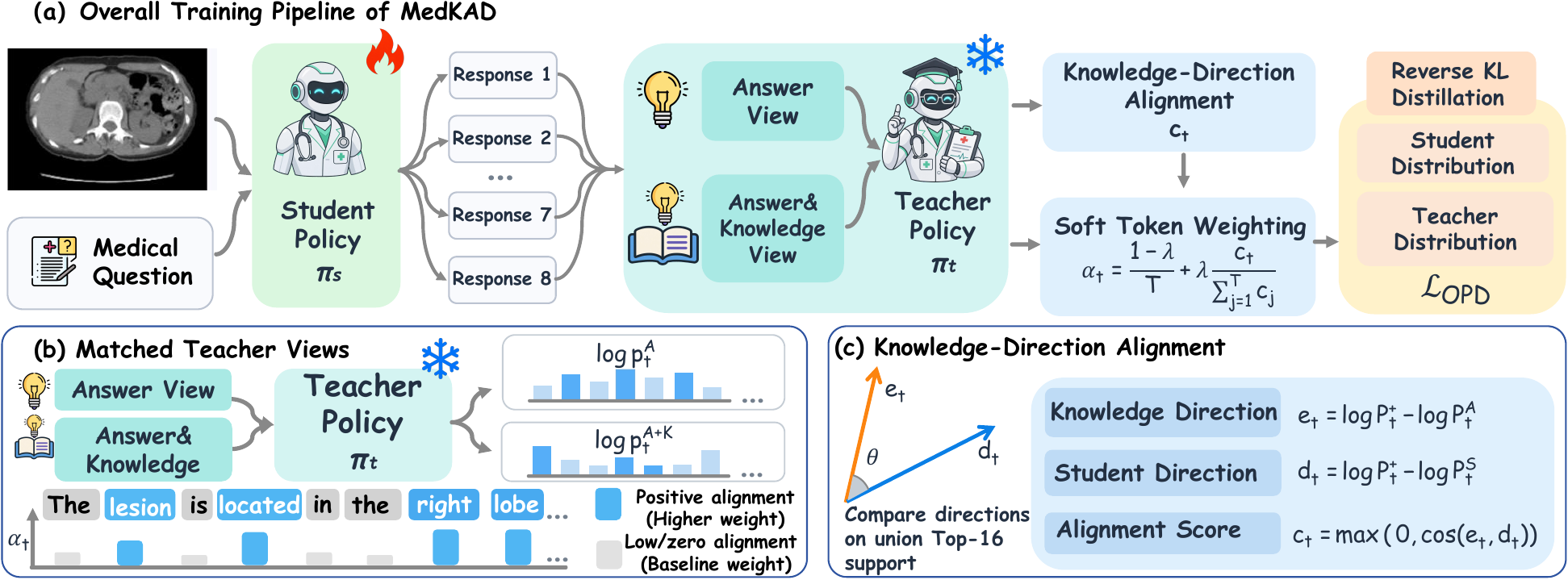}
    \captionsetup{skip=2pt}
    \caption{Overview of MedKAD.}
    \label{fig:medkad_framework}
\end{figure*}

\section{Related Work}
\label{sec:related}

\noindent\textbf{General and Medical Vision-Language Models.}
General vision-language models provide a foundation for open-ended visual question answering. BLIP-2 connects pretrained vision and language models~\cite{li2023blip}, while MiniGPT-4 aligns a pretrained visual encoder with a large language model through a lightweight projection layer~\cite{zhu2024minigpt}. LLaVA further develops multimodal interaction through visual instruction tuning~\cite{liu2023visual}. Medical models adapt these approaches using domain-specific data. Med-Flamingo learns from medical image--text corpora, whereas LLaVA-Med uses medical visual instruction data~\cite{moor2023med,li2023llava}. MedCLIP, BiomedCLIP, and PubMedCLIP focus on learning medical image--text representations~\cite{wang2022medclip,zhang2023biomedclip,eslami2023pubmedclip}. CheXagent extends multimodal modeling to chest X-ray tasks~\cite{chen2024vision}, while K2Sight grounds medical abnormalities through interpretable visual attributes~\cite{li2026knowledge}. These studies improve medical visual understanding through representation learning, instruction tuning, and specialized modeling. However, they do not directly establish whether the supervision transferred from a teacher to a student during on-policy distillation is supported by relevant medical knowledge.

\noindent\textbf{Reliability of Distillation Supervision.}
Prior work improves teacher supervision at three levels. (a) \textbf{Sample filtering:} distill-SFT retains samples answered correctly by the teacher, while TGOPD assesses teacher reliability for each question before deciding whether to apply token-level distillation~\cite{martinelli2026audit,zhang2026verify}. However, correct answers may still accompany medically flawed reasoning~\cite{jiang2026better}. GEMeX and Med-StepBench evaluate visual grounding and reasoning steps, respectively~\cite{liu2025gemex,nguyen2026med}. Perturbation studies further show that medical VQA answer accuracy and explanation quality can diverge~\cite{moll2025evaluating}. Other studies examine the effects of prompt pressure on medical visual grounding~\cite{aranya2026agree} and the role of visual grounding in reducing hallucinations in general vision-language models~\cite{favero2024multi}. (b) \textbf{Content enrichment:} SCOTT elicits rationales supporting correct answers~\cite{wang2023scott}, MedThink and Step-CoT provide medical reasoning-process supervision~\cite{gai2024medthink,fan2026step}, and AMANDA combines question decomposition with biomedical knowledge retrieval~\cite{wang2025amanda}. These methods enrich supervision, but its quality still depends on the reliability of the content itself. (c) \textbf{Position selection:} SA-OPD filters positions with weak input grounding and large distillation divergence~\cite{jiang2026teachers}, while ACPD repairs local reasoning errors preferred by the student~\cite{wang2026diagnosing}. These methods do not directly examine whether an answer-conditioned teacher's predictions on student-generated prefixes are supported by relevant medical knowledge.

\noindent\textbf{On-Policy Distillation.}
On-policy distillation (OPD) provides token-level teacher supervision along the student's own generated responses. MiniLLM~\cite{gu2023minillm} optimizes the student with reverse KL, while GKD~\cite{agarwal2024policy} uses teacher feedback on student-generated responses. Subsequent methods extend the information available to the teacher. OPSD~\cite{zhao2026self} supplies reference reasoning traces, while Vision-OPD~\cite{yuan2026vision} supplies image crops containing relevant visual evidence. Other methods adjust how supervision is allocated across generation positions. VA-OPD~\cite{liu2026visual} emphasizes positions that depend on visual detail, while DOPD~\cite{yu2026dopd} dynamically routes supervision based on advantage differences under privileged conditions. MedKAD connects teacher conditioning with supervision allocation by comparing answer-conditioned and knowledge-conditioned teacher predictions on the same student-generated prefixes and assigning additional weight according to the positive alignment between knowledge-induced changes and the student's learning direction.

\section{Methodology}
\label{sec:method}

\begin{table*}[t]
\centering
\captionsetup{skip=2pt}
\caption{OmniMedVQA accuracy across eight imaging modalities. All scores are reported as mean $\pm$ standard deviation. Gray cells show the zero-shot teacher--student gap $\Delta=T-S$. For $T>S$, blue denotes more than 50\% gap closure and green denotes reaching or exceeding the teacher. Bold and underline mark the best and second-best fine-tuned scores, including ties.}
\label{tab:main_modalities}
\fontsize{8.5}{10}\selectfont
\setlength{\tabcolsep}{3pt}
\renewcommand{\arraystretch}{1.12}
\resizebox{\linewidth}{!}{%
\begin{tabular}{lrrrrrrrrr}
\toprule
\textbf{Method} & \textbf{CT} & \textbf{MRI} & \textbf{X-ray} & \textbf{Ultrasound} & \textbf{Dermoscopy} & \textbf{Fundus} & \textbf{OCT} & \textbf{Microscopy} & \textbf{Avg.} \\
\midrule
Teacher policy (Qwen3-VL-4B)~\cite{bai2025qwen3} & 74.22{\color{gray}\scriptsize$\pm$1.14} & 72.00{\color{gray}\scriptsize$\pm$0.50} & 90.34{\color{gray}\scriptsize$\pm$0.90} & 79.78{\color{gray}\scriptsize$\pm$1.01} & 68.25{\color{gray}\scriptsize$\pm$1.80} & 82.07{\color{gray}\scriptsize$\pm$2.03} & 67.09{\color{gray}\scriptsize$\pm$2.49} & 82.22{\color{gray}\scriptsize$\pm$1.60} &  77.00{\color{gray}\scriptsize$\pm$0.55} \\
Student policy (Qwen3-VL-2B)~\cite{bai2025qwen3} & 69.44{\color{gray}\scriptsize$\pm$1.80} & 66.52{\color{gray}\scriptsize$\pm$0.96} & 80.80{\color{gray}\scriptsize$\pm$1.60} & 76.21{\color{gray}\scriptsize$\pm$1.68} & 65.89{\color{gray}\scriptsize$\pm$1.60} & 78.22{\color{gray}\scriptsize$\pm$2.20} & 62.78{\color{gray}\scriptsize$\pm$2.53} & 72.89{\color{gray}\scriptsize$\pm$1.90} &  71.59{\color{gray}\scriptsize$\pm$0.65} \\
$\Delta$ performance gap & \cellcolor{gapgray}\textit{+4.78} & \cellcolor{gapgray}\textit{+5.48} & \cellcolor{gapgray}\textit{+9.54} & \cellcolor{gapgray}\textit{+3.57} & \cellcolor{gapgray}\textit{+2.36} & \cellcolor{gapgray}\textit{+3.85} & \cellcolor{gapgray}\textit{+4.31} & \cellcolor{gapgray}\textit{+9.33} & \cellcolor{gapgray}\textit{+5.40} \\
\midrule
\multicolumn{10}{c}{\textbf{Zero-shot general VLMs}} \\
\midrule
BLIP-2~\cite{li2023blip} & 56.74{\color{gray}\scriptsize$\pm$2.93} & 41.32{\color{gray}\scriptsize$\pm$1.36} & 67.58{\color{gray}\scriptsize$\pm$1.68} & 37.27{\color{gray}\scriptsize$\pm$2.38} & 40.65{\color{gray}\scriptsize$\pm$2.95} & 46.24{\color{gray}\scriptsize$\pm$3.70} & 68.08{\color{gray}\scriptsize$\pm$2.68} & 50.40{\color{gray}\scriptsize$\pm$2.65} &  51.04{\color{gray}\scriptsize$\pm$0.93} \\
InstructBLIP~\cite{dai2023instructblip} & 28.72{\color{gray}\scriptsize$\pm$2.84} & 33.15{\color{gray}\scriptsize$\pm$2.10} & 61.04{\color{gray}\scriptsize$\pm$1.43} & 41.25{\color{gray}\scriptsize$\pm$2.31} & 62.22{\color{gray}\scriptsize$\pm$1.77} & 50.31{\color{gray}\scriptsize$\pm$3.36} & 42.59{\color{gray}\scriptsize$\pm$3.04} & 46.29{\color{gray}\scriptsize$\pm$2.90} &  45.70{\color{gray}\scriptsize$\pm$0.90} \\
LLaVA~\cite{liu2023visual} & 17.73{\color{gray}\scriptsize$\pm$3.95} & 26.72{\color{gray}\scriptsize$\pm$2.23} & 30.70{\color{gray}\scriptsize$\pm$2.87} & 18.66{\color{gray}\scriptsize$\pm$3.63} & 49.74{\color{gray}\scriptsize$\pm$2.53} & 47.11{\color{gray}\scriptsize$\pm$3.65} & 33.73{\color{gray}\scriptsize$\pm$3.27} & 28.87{\color{gray}\scriptsize$\pm$3.44} &  31.66{\color{gray}\scriptsize$\pm$1.15} \\
LLaMA-Adapter V2~\cite{gao2023llama} & 21.41{\color{gray}\scriptsize$\pm$3.61} & 26.63{\color{gray}\scriptsize$\pm$2.20} & 46.44{\color{gray}\scriptsize$\pm$2.63} & 34.05{\color{gray}\scriptsize$\pm$2.89} & 51.76{\color{gray}\scriptsize$\pm$1.99} & 50.74{\color{gray}\scriptsize$\pm$3.41} & 33.00{\color{gray}\scriptsize$\pm$4.00} & 38.66{\color{gray}\scriptsize$\pm$2.97} &  37.84{\color{gray}\scriptsize$\pm$1.07} \\
MiniGPT-4~\cite{zhu2024minigpt} & 22.81{\color{gray}\scriptsize$\pm$3.72} & 27.48{\color{gray}\scriptsize$\pm$2.84} & 38.30{\color{gray}\scriptsize$\pm$2.94} & 25.50{\color{gray}\scriptsize$\pm$2.97} & 40.25{\color{gray}\scriptsize$\pm$1.42} & 38.33{\color{gray}\scriptsize$\pm$3.88} & 31.40{\color{gray}\scriptsize$\pm$3.90} & 36.23{\color{gray}\scriptsize$\pm$3.03} &  32.54{\color{gray}\scriptsize$\pm$1.12} \\
Qwen3-VL-8B~\cite{bai2025qwen3} & 74.82{\color{gray}\scriptsize$\pm$1.50} & 73.33{\color{gray}\scriptsize$\pm$1.03} & 85.63{\color{gray}\scriptsize$\pm$1.11} & 80.78{\color{gray}\scriptsize$\pm$1.34} & 72.72{\color{gray}\scriptsize$\pm$1.71} & 83.36{\color{gray}\scriptsize$\pm$2.40} & 72.33{\color{gray}\scriptsize$\pm$2.78} & 80.00{\color{gray}\scriptsize$\pm$1.71} &  77.87{\color{gray}\scriptsize$\pm$0.63} \\
Qwen3-VL-32B~\cite{bai2025qwen3} & 77.56{\color{gray}\scriptsize$\pm$1.03} & 84.11{\color{gray}\scriptsize$\pm$0.55} & 94.70{\color{gray}\scriptsize$\pm$0.70} & 85.33{\color{gray}\scriptsize$\pm$0.89} & 75.68{\color{gray}\scriptsize$\pm$1.99} & 88.00{\color{gray}\scriptsize$\pm$1.92} & 83.89{\color{gray}\scriptsize$\pm$1.70} & 87.11{\color{gray}\scriptsize$\pm$0.81} &  84.55{\color{gray}\scriptsize$\pm$0.46} \\
\midrule
\multicolumn{10}{c}{\textbf{Zero-shot medical VLMs}} \\
\midrule
LLaVA-Med~\cite{li2023llava} & 18.69{\color{gray}\scriptsize$\pm$3.68} & 27.47{\color{gray}\scriptsize$\pm$2.23} & 30.68{\color{gray}\scriptsize$\pm$2.65} & 29.88{\color{gray}\scriptsize$\pm$2.92} & 44.95{\color{gray}\scriptsize$\pm$2.60} & 39.03{\color{gray}\scriptsize$\pm$3.91} & 34.61{\color{gray}\scriptsize$\pm$3.10} & 33.29{\color{gray}\scriptsize$\pm$3.20} &  32.33{\color{gray}\scriptsize$\pm$1.09} \\
RadFM~\cite{wu2025towards} & 27.56{\color{gray}\scriptsize$\pm$2.56} & 24.06{\color{gray}\scriptsize$\pm$2.45} & 30.95{\color{gray}\scriptsize$\pm$2.98} & 16.57{\color{gray}\scriptsize$\pm$3.47} & 39.21{\color{gray}\scriptsize$\pm$2.89} & 36.89{\color{gray}\scriptsize$\pm$3.68} & 32.80{\color{gray}\scriptsize$\pm$3.96} & 27.97{\color{gray}\scriptsize$\pm$3.43} &  29.50{\color{gray}\scriptsize$\pm$1.14} \\
Med-Flamingo~\cite{moor2023med} & 38.47{\color{gray}\scriptsize$\pm$2.94} & 40.56{\color{gray}\scriptsize$\pm$2.26} & 30.34{\color{gray}\scriptsize$\pm$2.39} & 24.64{\color{gray}\scriptsize$\pm$1.94} & 32.43{\color{gray}\scriptsize$\pm$2.79} & 30.12{\color{gray}\scriptsize$\pm$4.23} & 26.51{\color{gray}\scriptsize$\pm$4.23} & 19.93{\color{gray}\scriptsize$\pm$4.95} &  30.38{\color{gray}\scriptsize$\pm$1.19} \\
MedVInT~\cite{zhang2023pmc} & 40.74{\color{gray}\scriptsize$\pm$2.37} & 43.10{\color{gray}\scriptsize$\pm$1.70} & 55.10{\color{gray}\scriptsize$\pm$1.84} & 41.26{\color{gray}\scriptsize$\pm$1.68} & 29.11{\color{gray}\scriptsize$\pm$3.43} & 31.84{\color{gray}\scriptsize$\pm$4.07} & 23.26{\color{gray}\scriptsize$\pm$4.57} & 32.00{\color{gray}\scriptsize$\pm$3.26} &  37.05{\color{gray}\scriptsize$\pm$1.08} \\
HuatuoGPT-Vision~\cite{chen2024towards} & 35.30{\color{gray}\scriptsize$\pm$3.10} & 40.40{\color{gray}\scriptsize$\pm$1.77} & 41.50{\color{gray}\scriptsize$\pm$1.52} & 60.10{\color{gray}\scriptsize$\pm$1.76} & 53.10{\color{gray}\scriptsize$\pm$2.03} & 51.40{\color{gray}\scriptsize$\pm$3.48} & 59.30{\color{gray}\scriptsize$\pm$2.92} & 62.30{\color{gray}\scriptsize$\pm$2.77} &  50.43{\color{gray}\scriptsize$\pm$0.89} \\
HealthGPT~\cite{lin2025healthgpt} & 35.50{\color{gray}\scriptsize$\pm$1.27} & 78.50{\color{gray}\scriptsize$\pm$0.98} & 81.90{\color{gray}\scriptsize$\pm$1.60} & 51.40{\color{gray}\scriptsize$\pm$1.80} & 64.90{\color{gray}\scriptsize$\pm$2.64} & 54.60{\color{gray}\scriptsize$\pm$3.80} & 86.30{\color{gray}\scriptsize$\pm$1.25} & 88.20{\color{gray}\scriptsize$\pm$0.79} &  67.66{\color{gray}\scriptsize$\pm$0.71} \\
Lingshu-7B~\cite{xu2026lingshu} & 67.15{\color{gray}\scriptsize$\pm$1.31} & 62.72{\color{gray}\scriptsize$\pm$0.90} & 79.95{\color{gray}\scriptsize$\pm$1.69} & 72.11{\color{gray}\scriptsize$\pm$1.55} & 81.36{\color{gray}\scriptsize$\pm$1.71} & 71.67{\color{gray}\scriptsize$\pm$2.03} & 74.41{\color{gray}\scriptsize$\pm$2.50} & 70.77{\color{gray}\scriptsize$\pm$2.12} &  72.52{\color{gray}\scriptsize$\pm$0.63} \\
HealthGPT-Pro-4B~\cite{lin2025healthgpt} & 67.04{\color{gray}\scriptsize$\pm$1.25} & 68.16{\color{gray}\scriptsize$\pm$0.87} & 79.73{\color{gray}\scriptsize$\pm$1.54} & 67.35{\color{gray}\scriptsize$\pm$1.59} & 77.77{\color{gray}\scriptsize$\pm$1.75} & 75.62{\color{gray}\scriptsize$\pm$2.03} & 78.17{\color{gray}\scriptsize$\pm$2.13} & 72.68{\color{gray}\scriptsize$\pm$2.03} &  73.32{\color{gray}\scriptsize$\pm$0.60} \\
HealthGPT-Pro-8B~\cite{lin2025healthgpt} & 71.29{\color{gray}\scriptsize$\pm$1.21} & 66.07{\color{gray}\scriptsize$\pm$0.86} & 81.25{\color{gray}\scriptsize$\pm$1.49} & 66.30{\color{gray}\scriptsize$\pm$1.53} & 75.77{\color{gray}\scriptsize$\pm$1.85} & 74.29{\color{gray}\scriptsize$\pm$2.16} & 83.05{\color{gray}\scriptsize$\pm$1.86} & 77.79{\color{gray}\scriptsize$\pm$1.95} &  74.48{\color{gray}\scriptsize$\pm$0.59} \\
\midrule
\multicolumn{10}{c}{\textbf{Fine-tuned VLMs}} \\
\midrule
SFT~\cite{ouyang2022training} & 70.39{\color{gray}\scriptsize$\pm$1.70} & \cellcolor{gapblue}71.11{\color{gray}\scriptsize$\pm$0.81} & 82.87{\color{gray}\scriptsize$\pm$1.84} & \cellcolor{gapblue}79.41{\color{gray}\scriptsize$\pm$1.47} & \cellcolor{gapgreen}68.59{\color{gray}\scriptsize$\pm$2.31} & \cellcolor{gapgreen}82.11{\color{gray}\scriptsize$\pm$2.11} & \cellcolor{gapblue}65.78{\color{gray}\scriptsize$\pm$2.62} & \cellcolor{gapblue}78.56{\color{gray}\scriptsize$\pm$1.81} &  \cellcolor{gapblue}74.85{\color{gray}\scriptsize$\pm$0.67} \\
Vanilla OPD~\cite{agarwal2024policy} & \cellcolor{gapblue}71.89{\color{gray}\scriptsize$\pm$1.89} & \cellcolor{gapblue}70.33{\color{gray}\scriptsize$\pm$0.77} & 84.20{\color{gray}\scriptsize$\pm$1.37} & 77.88{\color{gray}\scriptsize$\pm$1.49} & \cellcolor{gapblue}67.56{\color{gray}\scriptsize$\pm$2.40} & \cellcolor{gapblue}81.00{\color{gray}\scriptsize$\pm$1.81} & \cellcolor{gapblue}66.79{\color{gray}\scriptsize$\pm$2.47} & \cellcolor{gapblue}79.22{\color{gray}\scriptsize$\pm$1.84} &  \cellcolor{gapblue}74.86{\color{gray}\scriptsize$\pm$0.65} \\
Uni-OPD~\cite{hou2026uni} & \cellcolor{gapgreen}78.33{\color{gray}\scriptsize$\pm$1.63} & \cellcolor{gapgreen}\underline{77.22}{\color{gray}\scriptsize$\pm$0.63} & \cellcolor{gapblue}89.44{\color{gray}\scriptsize$\pm$1.60} & \cellcolor{gapgreen}80.36{\color{gray}\scriptsize$\pm$1.14} & \cellcolor{gapgreen}75.70{\color{gray}\scriptsize$\pm$1.99} & \cellcolor{gapgreen}\underline{83.44}{\color{gray}\scriptsize$\pm$1.79} & \cellcolor{gapgreen}80.89{\color{gray}\scriptsize$\pm$2.05} & \cellcolor{gapgreen}82.33{\color{gray}\scriptsize$\pm$1.66} &  \cellcolor{gapgreen}80.96{\color{gray}\scriptsize$\pm$0.57} \\
VA-OPD~\cite{liu2026visual} & \cellcolor{gapgreen}\underline{80.56}{\color{gray}\scriptsize$\pm$1.90} & \cellcolor{gapgreen}74.89{\color{gray}\scriptsize$\pm$0.79} & \cellcolor{gapgreen}\underline{90.41}{\color{gray}\scriptsize$\pm$0.99} & \cellcolor{gapgreen}\underline{82.56}{\color{gray}\scriptsize$\pm$1.02} & \cellcolor{gapgreen}\underline{77.79}{\color{gray}\scriptsize$\pm$1.50} & \cellcolor{gapgreen}83.00{\color{gray}\scriptsize$\pm$2.23} & \cellcolor{gapgreen}\underline{81.33}{\color{gray}\scriptsize$\pm$2.13} & \cellcolor{gapgreen}\underline{84.00}{\color{gray}\scriptsize$\pm$1.74} &  \cellcolor{gapgreen}\underline{81.82}{\color{gray}\scriptsize$\pm$0.57} \\
\textbf{MedKAD (Ours)} & \cellcolor{gapgreen}\textbf{85.33}{\color{gray}\scriptsize$\pm$1.34} & \cellcolor{gapgreen}\textbf{81.60}{\color{gray}\scriptsize$\pm$0.86} & \cellcolor{gapgreen}\textbf{93.55}{\color{gray}\scriptsize$\pm$1.60} & \cellcolor{gapgreen}\textbf{86.79}{\color{gray}\scriptsize$\pm$1.15} & \cellcolor{gapgreen}\textbf{81.81}{\color{gray}\scriptsize$\pm$1.93} & \cellcolor{gapgreen}\textbf{87.65}{\color{gray}\scriptsize$\pm$1.14} & \cellcolor{gapgreen}\textbf{85.00}{\color{gray}\scriptsize$\pm$1.92} & \cellcolor{gapgreen}\textbf{87.45}{\color{gray}\scriptsize$\pm$1.29} &  \cellcolor{gapgreen}\textbf{86.15}{\color{gray}\scriptsize$\pm$0.51} \\
\bottomrule
\end{tabular}
}
\end{table*}

\begin{table*}[t]
\centering
\captionsetup{skip=2pt}
\caption{OmniMedVQA accuracy across five medical question types.}
\label{tab:main_question_types}
\fontsize{8.27}{9.73}\selectfont
\setlength{\tabcolsep}{3pt}
\renewcommand{\arraystretch}{1.12}
\begin{tabular*}{\linewidth}{@{}l@{\extracolsep{\fill}}rrrrrr@{}}
\toprule
\textbf{Method} & \textbf{\shortstack{Anatomy\\identification}} & \textbf{\shortstack{Disease\\diagnosis}} & \textbf{\shortstack{Lesion\\grading}} & \textbf{\shortstack{Modality\\recognition}} & \textbf{\shortstack{Other biological\\attributes}} & \textbf{Avg.} \\
\midrule
Teacher policy (Qwen3-VL-4B)~\cite{bai2025qwen3} & 74.02{\color{gray}\scriptsize$\pm$1.94} & 71.24{\color{gray}\scriptsize$\pm$0.92} & 79.89{\color{gray}\scriptsize$\pm$1.80} & 99.77{\color{gray}\scriptsize$\pm$0.19} & 75.89{\color{gray}\scriptsize$\pm$2.21} & 80.16{\color{gray}\scriptsize$\pm$0.71} \\
Student policy (Qwen3-VL-2B)~\cite{bai2025qwen3} & 74.36{\color{gray}\scriptsize$\pm$1.80} & 64.52{\color{gray}\scriptsize$\pm$1.03} & 72.67{\color{gray}\scriptsize$\pm$2.23} & 99.77{\color{gray}\scriptsize$\pm$0.19} & 67.89{\color{gray}\scriptsize$\pm$2.68} & 75.84{\color{gray}\scriptsize$\pm$0.81} \\
$\Delta$ performance gap & \cellcolor{gapgray}\textit{-0.34} & \cellcolor{gapgray}\textit{+6.72} & \cellcolor{gapgray}\textit{+7.22} & \cellcolor{gapgray}\textit{+0.00} & \cellcolor{gapgray}\textit{+8.00} & \cellcolor{gapgray}\textit{+4.32} \\
\midrule
\multicolumn{7}{c}{\textbf{Zero-shot general VLMs}} \\
\midrule
BLIP-2~\cite{li2023blip} & 44.39{\color{gray}\scriptsize$\pm$3.30} & 44.51{\color{gray}\scriptsize$\pm$1.87} & 29.03{\color{gray}\scriptsize$\pm$3.62} & 68.19{\color{gray}\scriptsize$\pm$2.40} & 67.95{\color{gray}\scriptsize$\pm$2.49} & 50.81{\color{gray}\scriptsize$\pm$1.26} \\
InstructBLIP~\cite{dai2023instructblip} & 44.35{\color{gray}\scriptsize$\pm$3.24} & 32.29{\color{gray}\scriptsize$\pm$1.94} & 59.25{\color{gray}\scriptsize$\pm$2.40} & 75.27{\color{gray}\scriptsize$\pm$2.12} & 23.72{\color{gray}\scriptsize$\pm$3.58} & 46.98{\color{gray}\scriptsize$\pm$1.22} \\
LLaVA~\cite{liu2023visual} & 25.86{\color{gray}\scriptsize$\pm$3.79} & 29.10{\color{gray}\scriptsize$\pm$2.21} & 43.95{\color{gray}\scriptsize$\pm$2.30} & 21.36{\color{gray}\scriptsize$\pm$3.50} & 31.90{\color{gray}\scriptsize$\pm$3.30} & 30.43{\color{gray}\scriptsize$\pm$1.38} \\
LLaMA-Adapter V2~\cite{gao2023llama} & 33.72{\color{gray}\scriptsize$\pm$3.51} & 31.19{\color{gray}\scriptsize$\pm$1.87} & 41.99{\color{gray}\scriptsize$\pm$3.19} & 37.29{\color{gray}\scriptsize$\pm$3.36} & 34.22{\color{gray}\scriptsize$\pm$3.11} & 35.68{\color{gray}\scriptsize$\pm$1.37} \\
MiniGPT-4~\cite{zhu2024minigpt} & 28.88{\color{gray}\scriptsize$\pm$3.66} & 30.47{\color{gray}\scriptsize$\pm$1.95} & 34.56{\color{gray}\scriptsize$\pm$3.76} & 26.43{\color{gray}\scriptsize$\pm$3.73} & 30.36{\color{gray}\scriptsize$\pm$2.97} & 30.14{\color{gray}\scriptsize$\pm$1.47} \\
Qwen3-VL-8B~\cite{bai2025qwen3} & 75.99{\color{gray}\scriptsize$\pm$1.33} & 71.56{\color{gray}\scriptsize$\pm$0.92} & 74.78{\color{gray}\scriptsize$\pm$2.05} & 99.89{\color{gray}\scriptsize$\pm$0.04} & 72.11{\color{gray}\scriptsize$\pm$2.85} & 78.87{\color{gray}\scriptsize$\pm$0.77} \\
Qwen3-VL-32B~\cite{bai2025qwen3} & 79.90{\color{gray}\scriptsize$\pm$1.40} & 76.46{\color{gray}\scriptsize$\pm$0.89} & 81.89{\color{gray}\scriptsize$\pm$1.96} & 99.10{\color{gray}\scriptsize$\pm$0.52} & 80.78{\color{gray}\scriptsize$\pm$1.71} & 83.63{\color{gray}\scriptsize$\pm$0.63} \\
\midrule
\multicolumn{7}{c}{\textbf{Zero-shot medical VLMs}} \\
\midrule
LLaVA-Med~\cite{li2023llava} & 29.53{\color{gray}\scriptsize$\pm$3.79} & 29.22{\color{gray}\scriptsize$\pm$1.91} & 34.18{\color{gray}\scriptsize$\pm$3.70} & 26.93{\color{gray}\scriptsize$\pm$3.54} & 33.08{\color{gray}\scriptsize$\pm$3.87} & 30.59{\color{gray}\scriptsize$\pm$1.54} \\
RadFM~\cite{wu2025towards} & 13.31{\color{gray}\scriptsize$\pm$4.46} & 21.69{\color{gray}\scriptsize$\pm$2.01} & 30.35{\color{gray}\scriptsize$\pm$3.81} & 26.64{\color{gray}\scriptsize$\pm$3.77} & 43.85{\color{gray}\scriptsize$\pm$3.34} & 27.17{\color{gray}\scriptsize$\pm$1.60} \\
Med-Flamingo~\cite{moor2023med} & 24.93{\color{gray}\scriptsize$\pm$4.40} & 38.90{\color{gray}\scriptsize$\pm$1.93} & 30.74{\color{gray}\scriptsize$\pm$3.22} & 30.19{\color{gray}\scriptsize$\pm$3.42} & 14.18{\color{gray}\scriptsize$\pm$3.79} & 27.79{\color{gray}\scriptsize$\pm$1.54} \\
MedVInT~\cite{zhang2023pmc} & 40.26{\color{gray}\scriptsize$\pm$3.28} & 35.78{\color{gray}\scriptsize$\pm$1.71} & 12.77{\color{gray}\scriptsize$\pm$3.93} & 68.10{\color{gray}\scriptsize$\pm$2.52} & 30.30{\color{gray}\scriptsize$\pm$2.38} & 37.44{\color{gray}\scriptsize$\pm$1.28} \\
HuatuoGPT-Vision~\cite{chen2024towards} & 68.53{\color{gray}\scriptsize$\pm$2.52} & 56.05{\color{gray}\scriptsize$\pm$1.21} & 47.38{\color{gray}\scriptsize$\pm$2.97} & 96.53{\color{gray}\scriptsize$\pm$0.52} & 74.10{\color{gray}\scriptsize$\pm$2.46} & 68.52{\color{gray}\scriptsize$\pm$0.96} \\
HealthGPT~\cite{lin2025healthgpt} & 45.98{\color{gray}\scriptsize$\pm$3.32} & 52.46{\color{gray}\scriptsize$\pm$1.12} & 33.57{\color{gray}\scriptsize$\pm$3.03} & 91.18{\color{gray}\scriptsize$\pm$0.75} & 58.00{\color{gray}\scriptsize$\pm$2.72} & 56.24{\color{gray}\scriptsize$\pm$1.08} \\
Lingshu-7B~\cite{xu2026lingshu} & 72.15{\color{gray}\scriptsize$\pm$1.93} & 63.12{\color{gray}\scriptsize$\pm$1.08} & 57.70{\color{gray}\scriptsize$\pm$2.68} & 98.76{\color{gray}\scriptsize$\pm$0.39} & 66.81{\color{gray}\scriptsize$\pm$2.68} & 71.71{\color{gray}\scriptsize$\pm$0.88} \\
HealthGPT-Pro-4B~\cite{lin2025healthgpt} & 69.40{\color{gray}\scriptsize$\pm$2.73} & 66.95{\color{gray}\scriptsize$\pm$1.03} & 61.98{\color{gray}\scriptsize$\pm$2.95} & 96.83{\color{gray}\scriptsize$\pm$0.47} & 73.29{\color{gray}\scriptsize$\pm$2.41} & 73.69{\color{gray}\scriptsize$\pm$0.96} \\
HealthGPT-Pro-8B~\cite{lin2025healthgpt} & 69.23{\color{gray}\scriptsize$\pm$2.61} & 66.74{\color{gray}\scriptsize$\pm$1.06} & 61.75{\color{gray}\scriptsize$\pm$2.75} & 97.06{\color{gray}\scriptsize$\pm$0.49} & 75.33{\color{gray}\scriptsize$\pm$2.38} & 74.02{\color{gray}\scriptsize$\pm$0.93} \\
\midrule
\multicolumn{7}{c}{\textbf{Fine-tuned VLMs}} \\
\midrule
SFT~\cite{ouyang2022training} & 77.37{\color{gray}\scriptsize$\pm$1.88} & \cellcolor{gapblue}68.20{\color{gray}\scriptsize$\pm$1.20} & \cellcolor{gapblue}78.67{\color{gray}\scriptsize$\pm$2.26} & 96.55{\color{gray}\scriptsize$\pm$0.79} & \cellcolor{gapgreen}76.67{\color{gray}\scriptsize$\pm$2.29} & \cellcolor{gapblue}79.49{\color{gray}\scriptsize$\pm$0.80} \\
Vanilla OPD~\cite{agarwal2024policy} & 74.23{\color{gray}\scriptsize$\pm$1.92} & \cellcolor{gapblue}70.62{\color{gray}\scriptsize$\pm$1.04} & \cellcolor{gapblue}77.78{\color{gray}\scriptsize$\pm$2.13} & 99.40{\color{gray}\scriptsize$\pm$0.23} & \cellcolor{gapblue}73.11{\color{gray}\scriptsize$\pm$2.32} & \cellcolor{gapblue}79.03{\color{gray}\scriptsize$\pm$0.77} \\
Uni-OPD~\cite{hou2026uni} & 81.11{\color{gray}\scriptsize$\pm$1.72} & \cellcolor{gapgreen}73.44{\color{gray}\scriptsize$\pm$0.70} & \cellcolor{gapgreen}81.33{\color{gray}\scriptsize$\pm$2.43} & \underline{99.89}{\color{gray}\scriptsize$\pm$0.07} & \cellcolor{gapgreen}82.67{\color{gray}\scriptsize$\pm$1.48} & \cellcolor{gapgreen}83.69{\color{gray}\scriptsize$\pm$0.68} \\
VA-OPD~\cite{liu2026visual} & \underline{82.27}{\color{gray}\scriptsize$\pm$1.65} & \cellcolor{gapgreen}\underline{76.59}{\color{gray}\scriptsize$\pm$0.81} & \cellcolor{gapgreen}\underline{83.67}{\color{gray}\scriptsize$\pm$1.71} & \underline{99.89}{\color{gray}\scriptsize$\pm$0.04} & \cellcolor{gapgreen}\underline{83.78}{\color{gray}\scriptsize$\pm$1.35} & \cellcolor{gapgreen}\underline{85.24}{\color{gray}\scriptsize$\pm$0.57} \\
\textbf{MedKAD (Ours)} & \textbf{85.73}{\color{gray}\scriptsize$\pm$1.22} & \cellcolor{gapgreen}\textbf{81.85}{\color{gray}\scriptsize$\pm$0.77} & \cellcolor{gapgreen}\textbf{87.50}{\color{gray}\scriptsize$\pm$1.24} & \textbf{100.00}{\color{gray}\scriptsize$\pm$0.00} & \cellcolor{gapgreen}\textbf{86.40}{\color{gray}\scriptsize$\pm$1.14} & \cellcolor{gapgreen}\textbf{88.30}{\color{gray}\scriptsize$\pm$0.44} \\
\bottomrule
\end{tabular*}
\end{table*}

\begin{table*}[t]
\centering
\captionsetup{skip=2pt}
\caption{OmniMedVQA accuracy across teacher--student model pairs and imaging modalities. Bold and underline mark the best and second-best distilled scores within each pair, including ties.}
\label{tab:scaling_modalities}
\fontsize{8.5}{10}\selectfont
\setlength{\tabcolsep}{3pt}
\renewcommand{\arraystretch}{1.12}
\resizebox{\linewidth}{!}{%
\begin{tabular}{llrrrrrrrrr}
\toprule
\textbf{Model pair} & \textbf{Method} & \textbf{CT} & \textbf{MRI} & \textbf{X-ray} & \textbf{Ultras.} & \textbf{Dermo.} & \textbf{Fundus} & \textbf{OCT} & \textbf{Micro.} & \textbf{Avg.} \\
\midrule
\multirow{3}{*}{\shortstack[l]{Base\\models}} & Qwen3-VL-8B & 74.82{\color{gray}\scriptsize$\pm$1.50} & 73.33{\color{gray}\scriptsize$\pm$1.03} & 85.63{\color{gray}\scriptsize$\pm$1.11} & 80.78{\color{gray}\scriptsize$\pm$1.34} & 72.72{\color{gray}\scriptsize$\pm$1.71} & 83.36{\color{gray}\scriptsize$\pm$2.40} & 72.33{\color{gray}\scriptsize$\pm$2.78} & 80.00{\color{gray}\scriptsize$\pm$1.71} &  77.87{\color{gray}\scriptsize$\pm$0.63} \\
 & Qwen3-VL-4B & 74.22{\color{gray}\scriptsize$\pm$1.14} & 72.00{\color{gray}\scriptsize$\pm$0.50} & 90.34{\color{gray}\scriptsize$\pm$0.90} & 79.78{\color{gray}\scriptsize$\pm$1.01} & 68.25{\color{gray}\scriptsize$\pm$1.80} & 82.07{\color{gray}\scriptsize$\pm$2.03} & 67.09{\color{gray}\scriptsize$\pm$2.49} & 82.22{\color{gray}\scriptsize$\pm$1.60} &  77.00{\color{gray}\scriptsize$\pm$0.55} \\
 & Qwen3-VL-2B & 69.44{\color{gray}\scriptsize$\pm$1.80} & 66.52{\color{gray}\scriptsize$\pm$0.96} & 80.80{\color{gray}\scriptsize$\pm$1.60} & 76.21{\color{gray}\scriptsize$\pm$1.68} & 65.89{\color{gray}\scriptsize$\pm$1.60} & 78.22{\color{gray}\scriptsize$\pm$2.20} & 62.78{\color{gray}\scriptsize$\pm$2.53} & 72.89{\color{gray}\scriptsize$\pm$1.90} &  71.59{\color{gray}\scriptsize$\pm$0.65} \\
\midrule
\multirow{3}{*}{\shortstack[l]{Qwen3-VL-4B\\$\downarrow$\\Qwen3-VL-2B}} & $\Delta$ performance gap & \cellcolor{gapgray}\textit{+4.78} & \cellcolor{gapgray}\textit{+5.48} & \cellcolor{gapgray}\textit{+9.54} & \cellcolor{gapgray}\textit{+3.57} & \cellcolor{gapgray}\textit{+2.36} & \cellcolor{gapgray}\textit{+3.85} & \cellcolor{gapgray}\textit{+4.31} & \cellcolor{gapgray}\textit{+9.33} & \cellcolor{gapgray}\textit{+5.40} \\
 & Vanilla OPD & \cellcolor{gapblue}\underline{71.89}{\color{gray}\scriptsize$\pm$1.89} & \cellcolor{gapblue}\underline{70.33}{\color{gray}\scriptsize$\pm$0.77} & \underline{84.20}{\color{gray}\scriptsize$\pm$1.37} & \underline{77.88}{\color{gray}\scriptsize$\pm$1.49} & \cellcolor{gapblue}\underline{67.56}{\color{gray}\scriptsize$\pm$2.40} & \cellcolor{gapblue}\underline{81.00}{\color{gray}\scriptsize$\pm$1.81} & \cellcolor{gapblue}\underline{66.79}{\color{gray}\scriptsize$\pm$2.47} & \cellcolor{gapblue}\underline{79.22}{\color{gray}\scriptsize$\pm$1.84} &  \cellcolor{gapblue}\underline{74.86}{\color{gray}\scriptsize$\pm$0.65} \\
 & \textbf{MedKAD (Ours)} & \cellcolor{gapgreen}\textbf{85.33}{\color{gray}\scriptsize$\pm$1.34} & \cellcolor{gapgreen}\textbf{81.60}{\color{gray}\scriptsize$\pm$0.86} & \cellcolor{gapgreen}\textbf{93.55}{\color{gray}\scriptsize$\pm$1.60} & \cellcolor{gapgreen}\textbf{86.79}{\color{gray}\scriptsize$\pm$1.15} & \cellcolor{gapgreen}\textbf{81.81}{\color{gray}\scriptsize$\pm$1.93} & \cellcolor{gapgreen}\textbf{87.65}{\color{gray}\scriptsize$\pm$1.14} & \cellcolor{gapgreen}\textbf{85.00}{\color{gray}\scriptsize$\pm$1.92} & \cellcolor{gapgreen}\textbf{87.45}{\color{gray}\scriptsize$\pm$1.29} &  \cellcolor{gapgreen}\textbf{86.15}{\color{gray}\scriptsize$\pm$0.51} \\
\midrule
\multirow{3}{*}{\shortstack[l]{Qwen3-VL-8B\\$\downarrow$\\Qwen3-VL-2B}} & $\Delta$ performance gap & \cellcolor{gapgray}\textit{+5.38} & \cellcolor{gapgray}\textit{+6.81} & \cellcolor{gapgray}\textit{+4.83} & \cellcolor{gapgray}\textit{+4.57} & \cellcolor{gapgray}\textit{+6.83} & \cellcolor{gapgray}\textit{+5.14} & \cellcolor{gapgray}\textit{+9.55} & \cellcolor{gapgray}\textit{+7.11} & \cellcolor{gapgray}\textit{+6.28} \\
 & Vanilla OPD & \cellcolor{gapblue}\underline{72.46}{\color{gray}\scriptsize$\pm$2.56} & \cellcolor{gapblue}\underline{71.22}{\color{gray}\scriptsize$\pm$0.75} & \cellcolor{gapblue}\underline{83.82}{\color{gray}\scriptsize$\pm$1.50} & \underline{78.25}{\color{gray}\scriptsize$\pm$1.53} & \cellcolor{gapblue}\underline{70.58}{\color{gray}\scriptsize$\pm$2.68} & \cellcolor{gapblue}\underline{82.33}{\color{gray}\scriptsize$\pm$1.70} & \cellcolor{gapblue}\underline{70.66}{\color{gray}\scriptsize$\pm$2.30} & \cellcolor{gapblue}\underline{78.14}{\color{gray}\scriptsize$\pm$1.88} &  \cellcolor{gapblue}\underline{75.93}{\color{gray}\scriptsize$\pm$0.69} \\
 & \textbf{MedKAD (Ours)} & \cellcolor{gapgreen}\textbf{86.62}{\color{gray}\scriptsize$\pm$1.19} & \cellcolor{gapgreen}\textbf{84.73}{\color{gray}\scriptsize$\pm$0.86} & \cellcolor{gapgreen}\textbf{94.95}{\color{gray}\scriptsize$\pm$0.73} & \cellcolor{gapgreen}\textbf{87.56}{\color{gray}\scriptsize$\pm$1.10} & \cellcolor{gapgreen}\textbf{84.43}{\color{gray}\scriptsize$\pm$1.28} & \cellcolor{gapgreen}\textbf{89.11}{\color{gray}\scriptsize$\pm$0.94} & \cellcolor{gapgreen}\textbf{88.31}{\color{gray}\scriptsize$\pm$1.44} & \cellcolor{gapgreen}\textbf{88.39}{\color{gray}\scriptsize$\pm$1.10} &  \cellcolor{gapgreen}\textbf{88.01}{\color{gray}\scriptsize$\pm$0.39} \\
\midrule
\multirow{3}{*}{\shortstack[l]{Qwen3-VL-8B\\$\downarrow$\\Qwen3-VL-4B}} & $\Delta$ performance gap & \cellcolor{gapgray}\textit{+0.60} & \cellcolor{gapgray}\textit{+1.33} & \cellcolor{gapgray}\textit{-4.71} & \cellcolor{gapgray}\textit{+1.00} & \cellcolor{gapgray}\textit{+4.47} & \cellcolor{gapgray}\textit{+1.29} & \cellcolor{gapgray}\textit{+5.24} & \cellcolor{gapgray}\textit{-2.22} & \cellcolor{gapgray}\textit{+0.88} \\
 & Vanilla OPD & \underline{74.33}{\color{gray}\scriptsize$\pm$1.97} & \underline{71.60}{\color{gray}\scriptsize$\pm$0.90} & \underline{86.92}{\color{gray}\scriptsize$\pm$1.32} & \cellcolor{gapblue}\underline{80.33}{\color{gray}\scriptsize$\pm$1.38} & \cellcolor{gapblue}\underline{71.35}{\color{gray}\scriptsize$\pm$2.77} & \underline{82.11}{\color{gray}\scriptsize$\pm$1.88} & \cellcolor{gapblue}\underline{71.56}{\color{gray}\scriptsize$\pm$2.25} & \underline{79.67}{\color{gray}\scriptsize$\pm$1.74} &  \underline{77.23}{\color{gray}\scriptsize$\pm$0.66} \\
 & \textbf{MedKAD (Ours)} & \cellcolor{gapgreen}\textbf{87.52}{\color{gray}\scriptsize$\pm$1.78} & \cellcolor{gapgreen}\textbf{86.11}{\color{gray}\scriptsize$\pm$0.65} & \textbf{96.36}{\color{gray}\scriptsize$\pm$0.86} & \cellcolor{gapgreen}\textbf{89.70}{\color{gray}\scriptsize$\pm$0.94} & \cellcolor{gapgreen}\textbf{87.67}{\color{gray}\scriptsize$\pm$1.21} & \cellcolor{gapgreen}\textbf{91.22}{\color{gray}\scriptsize$\pm$0.62} & \cellcolor{gapgreen}\textbf{90.22}{\color{gray}\scriptsize$\pm$0.96} & \textbf{90.87}{\color{gray}\scriptsize$\pm$0.72} &  \cellcolor{gapgreen}\textbf{89.96}{\color{gray}\scriptsize$\pm$0.36} \\
\bottomrule
\end{tabular}
}
\end{table*}

\begin{table*}[t]
\centering
\captionsetup{skip=2pt}
\caption{OmniMedVQA accuracy across teacher--student model pairs and question types.}
\label{tab:scaling_question_types}
\fontsize{7.92}{9.32}\selectfont
\setlength{\tabcolsep}{3pt}
\renewcommand{\arraystretch}{1.12}
\begin{tabular*}{\linewidth}{@{}ll@{\extracolsep{\fill}}rrrrrr@{}}
\toprule
\textbf{Model pair} & \textbf{Method} & \textbf{\shortstack{Anatomy\\identification}} & \textbf{\shortstack{Disease\\diagnosis}} & \textbf{\shortstack{Lesion\\grading}} & \textbf{\shortstack{Modality\\recognition}} & \textbf{\shortstack{Other biological\\attributes}} & \textbf{Avg.} \\
\midrule
\multirow{3}{*}{\shortstack[l]{Base\\models}} & Qwen3-VL-8B & 75.99{\color{gray}\scriptsize$\pm$1.33} & 71.56{\color{gray}\scriptsize$\pm$0.92} & 74.78{\color{gray}\scriptsize$\pm$2.05} & 99.89{\color{gray}\scriptsize$\pm$0.04} & 72.11{\color{gray}\scriptsize$\pm$2.85} & 78.87{\color{gray}\scriptsize$\pm$0.77} \\
 & Qwen3-VL-4B & 74.02{\color{gray}\scriptsize$\pm$1.94} & 71.24{\color{gray}\scriptsize$\pm$0.92} & 79.89{\color{gray}\scriptsize$\pm$1.80} & 99.77{\color{gray}\scriptsize$\pm$0.19} & 75.89{\color{gray}\scriptsize$\pm$2.21} & 80.16{\color{gray}\scriptsize$\pm$0.71} \\
 & Qwen3-VL-2B & 74.36{\color{gray}\scriptsize$\pm$1.80} & 64.52{\color{gray}\scriptsize$\pm$1.03} & 72.67{\color{gray}\scriptsize$\pm$2.23} & 99.77{\color{gray}\scriptsize$\pm$0.19} & 67.89{\color{gray}\scriptsize$\pm$2.68} & 75.84{\color{gray}\scriptsize$\pm$0.81} \\
\midrule
\multirow{3}{*}{\shortstack[l]{Qwen3-VL-4B\\$\downarrow$\\Qwen3-VL-2B}} & $\Delta$ performance gap & \cellcolor{gapgray}\textit{-0.34} & \cellcolor{gapgray}\textit{+6.72} & \cellcolor{gapgray}\textit{+7.22} & \cellcolor{gapgray}\textit{+0.00} & \cellcolor{gapgray}\textit{+8.00} & \cellcolor{gapgray}\textit{+4.32} \\
 & Vanilla OPD & \underline{74.23}{\color{gray}\scriptsize$\pm$1.92} & \cellcolor{gapblue}\underline{70.62}{\color{gray}\scriptsize$\pm$1.04} & \cellcolor{gapblue}\underline{77.78}{\color{gray}\scriptsize$\pm$2.13} & \underline{99.40}{\color{gray}\scriptsize$\pm$0.23} & \cellcolor{gapblue}\underline{73.11}{\color{gray}\scriptsize$\pm$2.32} & \cellcolor{gapblue}\underline{79.03}{\color{gray}\scriptsize$\pm$0.77} \\
 & \textbf{MedKAD (Ours)} & \textbf{85.73}{\color{gray}\scriptsize$\pm$1.22} & \cellcolor{gapgreen}\textbf{81.85}{\color{gray}\scriptsize$\pm$0.77} & \cellcolor{gapgreen}\textbf{87.50}{\color{gray}\scriptsize$\pm$1.24} & \textbf{100.00}{\color{gray}\scriptsize$\pm$0.00} & \cellcolor{gapgreen}\textbf{86.40}{\color{gray}\scriptsize$\pm$1.14} & \cellcolor{gapgreen}\textbf{88.30}{\color{gray}\scriptsize$\pm$0.44} \\
\midrule
\multirow{3}{*}{\shortstack[l]{Qwen3-VL-8B\\$\downarrow$\\Qwen3-VL-2B}} & $\Delta$ performance gap & \cellcolor{gapgray}\textit{+1.63} & \cellcolor{gapgray}\textit{+7.04} & \cellcolor{gapgray}\textit{+2.11} & \cellcolor{gapgray}\textit{+0.12} & \cellcolor{gapgray}\textit{+4.22} & \cellcolor{gapgray}\textit{+3.02} \\
 & Vanilla OPD & \underline{74.90}{\color{gray}\scriptsize$\pm$1.80} & \cellcolor{gapblue}\underline{70.41}{\color{gray}\scriptsize$\pm$0.85} & \underline{73.66}{\color{gray}\scriptsize$\pm$2.19} & \underline{99.81}{\color{gray}\scriptsize$\pm$0.13} & \cellcolor{gapblue}\underline{70.88}{\color{gray}\scriptsize$\pm$2.30} & \cellcolor{gapblue}\underline{77.93}{\color{gray}\scriptsize$\pm$0.75} \\
 & \textbf{MedKAD (Ours)} & \cellcolor{gapgreen}\textbf{86.39}{\color{gray}\scriptsize$\pm$1.12} & \cellcolor{gapgreen}\textbf{83.05}{\color{gray}\scriptsize$\pm$0.97} & \cellcolor{gapgreen}\textbf{90.11}{\color{gray}\scriptsize$\pm$1.27} & \cellcolor{gapgreen}\textbf{100.00}{\color{gray}\scriptsize$\pm$0.00} & \cellcolor{gapgreen}\textbf{87.78}{\color{gray}\scriptsize$\pm$0.80} & \cellcolor{gapgreen}\textbf{89.47}{\color{gray}\scriptsize$\pm$0.42} \\
\midrule
\multirow{3}{*}{\shortstack[l]{Qwen3-VL-8B\\$\downarrow$\\Qwen3-VL-4B}} & $\Delta$ performance gap & \cellcolor{gapgray}\textit{+1.97} & \cellcolor{gapgray}\textit{+0.32} & \cellcolor{gapgray}\textit{-5.11} & \cellcolor{gapgray}\textit{+0.12} & \cellcolor{gapgray}\textit{-3.78} & \cellcolor{gapgray}\textit{-1.30} \\
 & Vanilla OPD & \underline{73.70}{\color{gray}\scriptsize$\pm$1.85} & \cellcolor{gapgreen}\underline{71.67}{\color{gray}\scriptsize$\pm$0.84} & \underline{76.33}{\color{gray}\scriptsize$\pm$1.84} & \cellcolor{gapblue}\underline{99.86}{\color{gray}\scriptsize$\pm$0.10} & \underline{73.00}{\color{gray}\scriptsize$\pm$2.72} & \underline{78.91}{\color{gray}\scriptsize$\pm$0.77} \\
 & \textbf{MedKAD (Ours)} & \cellcolor{gapgreen}\textbf{89.98}{\color{gray}\scriptsize$\pm$0.97} & \cellcolor{gapgreen}\textbf{86.31}{\color{gray}\scriptsize$\pm$0.71} & \textbf{92.78}{\color{gray}\scriptsize$\pm$1.11} & \cellcolor{gapgreen}\textbf{100.00}{\color{gray}\scriptsize$\pm$0.00} & \textbf{90.22}{\color{gray}\scriptsize$\pm$1.17} & \textbf{91.86}{\color{gray}\scriptsize$\pm$0.40} \\
\bottomrule
\end{tabular*}
\end{table*}

\subsection{Preliminaries}
\label{sec:preliminaries_motivation}

\subsubsection{Problem Formulation}
\label{sec:opd_preliminaries}

 Given a medical image $v$ and a question $q$, the student policy $\pi_S$ generates a response $y=(y_1,\ldots,y_T)$. At each student-generated prefix $y_{<t}$, the student and teacher produce next-token distributions:
\begin{equation}
\begin{aligned}
P_t^S&=\pi_S(\cdot\mid v,q,y_{<t}),\\
P_t^T&=\pi_T(\cdot\mid v,q,y_{<t}).
\end{aligned}
\end{equation}
With reverse KL divergence, the token-level distillation loss is defined as
\begin{equation}
D_{\mathrm{KL}}(P_t^S\|P_t^T)
=\sum_{w\in\mathcal V}P_t^S(w)\log\frac{P_t^S(w)}{P_t^T(w)},
\end{equation}
where $\mathcal V$ denotes the vocabulary. Uniform OPD averages this loss over positions along student-generated trajectories:
\begin{equation}
\mathcal L_{\mathrm{OPD}}
=\mathbb E_{\substack{(v,q)\sim\mathcal D\\y\sim\pi_S(\cdot\mid v,q)}}
\left[\frac{1}{T}\sum_{t=1}^{T}D_{\mathrm{KL}}(P_t^S\|P_t^T)\right].
\label{eq:uniform_opd}
\end{equation}
OPD combines sampling from the student policy with token-level distribution matching. The student determines the prefixes encountered during training, and the teacher provides dense distributional supervision at these prefixes. This brings the supervision context closer to the student's own generation process and helps reduce prefix distribution mismatch between training and inference.

\subsubsection{Motivating Observations}
\label{sec:motivating_observations}

We conduct this analysis using Qwen3-VL-4B as the teacher and Qwen3-VL-2B as the student on CT questions from OmniMedVQA. We compare predictions from the same frozen teacher on identical student-generated prefixes under answer-only and answer-plus-medical-knowledge conditions. At each position, we use the token-ID-deduplicated union of the student and knowledge-conditioned teacher top-16 sets. Let $m_t$ denote the magnitude of the knowledge-induced prediction shift and $c_t$ the positive alignment between the knowledge and student learning directions. Both are defined in \cref{sec:knowledge_alignment}.

\noindent\textbf{Observation 1: Knowledge affects a subset of positions disproportionately.}
Knowledge-induced prediction shifts follow a long-tailed distribution. The 10\% of token positions with the largest shifts account for approximately 30\% of the total shift (\cref{fig:prediction_analysis}, left). Medical knowledge therefore does not change teacher predictions uniformly across positions.

\noindent\textbf{Observation 2: Large shifts need not provide a useful learning direction.}
Shift magnitude measures how much medical knowledge changes the teacher's predictions, but does not indicate whether that change points in the direction the student needs to move toward the knowledge-conditioned teacher. Among the 10\% of token positions with the largest shifts, approximately 35\% have zero positive alignment (\cref{fig:prediction_analysis}, middle). Weighting positions solely by shift magnitude may therefore amplify supervision signals that lack positive alignment.

\noindent\textbf{Observation 3: Highly aligned positions carry more consequential distillation signals.}
In \cref{fig:prediction_analysis} (right), Uniform is the unmasked baseline that assigns equal distillation weight to every generated position using the knowledge-conditioned teacher. We compare it with random masking and masking positions ranked by $m_t$ or $c_t$. High-m and High-c remove the highest-scoring 10\% of positions, Low-m and Low-c remove the lowest-scoring 10\%, and Random removes a random 10\%. The remaining distillation weights are renormalized in every masking condition. Masking highly aligned positions produces the largest accuracy drop, followed by masking high-shift positions. Late-training accuracy under random, low-shift, and low-alignment masking remains close to the unmasked baseline. Positive alignment thus identifies positions whose supervision is more consequential to student learning than shift magnitude alone.

Together, these observations show that knowledge affects teacher predictions unevenly, while the size of a prediction shift alone does not establish its value for learning. Uniform distillation may dilute the signals at highly aligned positions, whereas shift-based weighting may amplify signals without positive alignment. We therefore retain baseline supervision at every position and assign additional weight according to positive alignment.

\subsection{Knowledge-Conditioned Teacher Scoring}
\label{sec:knowledge_teacher}

Each training example consists of a medical image $v$, a question with answer candidates $q$, a ground-truth answer $a$, and relevant medical knowledge $K$. The ground-truth answer $a$ is provided to the teacher as an answer hint. The student generates a response conditioned on $(v,q)$. Along the same student-generated trajectory, we use a single frozen teacher under two conditioning contexts:
\begin{equation}
\begin{aligned}
P_t^A&=\pi_T(\cdot\mid v,q,a,y_{<t}),\\
P_t^+&=\pi_T(\cdot\mid v,q,a,K,y_{<t}).
\end{aligned}
\end{equation}
Here, $P_t^A$ denotes the answer-conditioned teacher and $P_t^+$ denotes the medical knowledge-conditioned teacher. Both conditions share the teacher parameters, image, question, ground-truth answer, and student-generated prefix. The knowledge condition additionally supplies relevant medical knowledge and instructs the teacher to use it when scoring. The teacher does not generate an independent response; it computes next-token distributions at the prefixes already generated by the student.

A direct comparison between $P_t^+$ and $P_t^S$ includes both knowledge-induced changes and pre-existing prediction differences between the teacher and student. Introducing $P_t^A$ allows us to characterize the changes caused by adding medical knowledge through a comparison of two conditions of the same teacher.

\subsection{Knowledge-Direction Alignment}
\label{sec:knowledge_alignment}

At each generation position, we separately take the $k$ highest-probability tokens from the student and knowledge-conditioned teacher, then form their union by token ID:
\begin{equation}
\begin{aligned}
S_t&=\operatorname{TopK}_{16}(P_t^S),\\
K_t&=\operatorname{TopK}_{16}(P_t^+),\\
C_t&=S_t\cup K_t.
\end{aligned}
\end{equation}
Duplicate token IDs appear only once, so $16\leq |C_t|\leq32$. The answer-conditioned teacher does not select candidate tokens; its probabilities are read at the token IDs in $C_t$. We gather original full-vocabulary log-probabilities from all three distributions at these IDs, so that each vector dimension refers to the same candidate token. We define the knowledge direction as
\begin{equation}
\mathbf e_t=
\left[\log P_t^+(w)-\log P_t^A(w)\right]_{w\in C_t}.
\end{equation}
We define the shift magnitude as $m_t=\|\mathbf e_t\|_2$
and the student learning direction as
\begin{equation}
\mathbf d_t=
\left[\log P_t^+(w)-\log P_t^S(w)\right]_{w\in C_t}.
\end{equation}
The vector $\mathbf e_t$ describes how medical knowledge changes the teacher's predictions over candidate tokens. The vector $\mathbf d_t$ describes the difference between the student and knowledge-conditioned teacher in log-probability space. We examine whether these changes point in a consistent direction, beyond measuring the magnitude of the knowledge-induced change.

Let their inner product be $r_t=\langle\mathbf e_t,\mathbf d_t\rangle$. For nonzero directions, define the cosine similarity
\begin{equation}
\rho_t=\frac{r_t}{\|\mathbf e_t\|_2\|\mathbf d_t\|_2}.
\end{equation}
We define the positive alignment score as
\begin{equation}
c_t=\begin{cases}
\max(0,\rho_t),&\substack{r_t>\delta,\;\|\mathbf e_t\|_2>0,\\\|\mathbf d_t\|_2>0},\\[4pt]
0,&\text{otherwise},
\end{cases}
\label{eq:alignment_score}
\end{equation}
where $\delta=10^{-6}$. A larger $c_t$ indicates that the prediction adjustment needed for the student to approach the knowledge-conditioned teacher is more directionally supported by the knowledge-induced change in teacher predictions. 

\subsection{Softly Weighted Distillation}
\label{sec:soft_distillation}

Retaining only positively aligned positions would remove teacher supervision from all remaining positions. These positions may still provide useful supervision for language organization, reasoning transitions, and answer expression. We therefore combine uniform baseline weights with alignment-based weights.

For a response with $T$ valid generated tokens, the uniform weight is $u_t=1/T$. We normalize the alignment scores within the response:
\begin{equation}
b_t=\begin{cases}
\displaystyle\frac{c_t}{\sum_{j=1}^{T}c_j},&\sum_{j=1}^{T}c_j>0,\\[6pt]
u_t,&\sum_{j=1}^{T}c_j=0.
\end{cases}
\end{equation}
The final position weight is
\begin{equation}
\alpha_t=(1-\lambda)u_t+\lambda b_t,\qquad 0\leq\lambda<1.
\label{eq:soft_weights}
\end{equation}
Our main configuration uses $\lambda=0.5$, allocating half of the weight uniformly across all positions and the other half according to positive alignment scores. Every valid position retains a weight of at least $0.5/T$, and each response satisfies $\sum_{t=1}^{T}\alpha_t=1$. If a response has no positive alignment scores, the weights reduce to a uniform distribution.

The alignment score uses the union $C_t$, but the distillation loss uses only the student's top-$k$ set $S_t$. For KL computation, we separately renormalize the student and knowledge-conditioned teacher probabilities on $S_t$:
\begin{equation}
\widetilde P_t^j(w)=\frac{P_t^j(w)}{\sum_{u\in S_t}P_t^j(u)},
\quad j\in\{S,+\},\;w\in S_t.
\end{equation}
The token-level reverse KL loss is
\begin{equation}
\begin{aligned}
\ell_t&=D_{\mathrm{KL}}\left(\widetilde P_t^S\middle\|\widetilde P_t^+\right)\\
&=\sum_{w\in S_t}\widetilde P_t^S(w)
\log\frac{\widetilde P_t^S(w)}{\widetilde P_t^+(w)}.
\end{aligned}
\end{equation}
The MedKAD objective for a single response is then
\begin{equation}
\mathcal L_{\mathrm{MedKAD}}(y)=\sum_{t=1}^{T}\alpha_t\ell_t.
\end{equation}
During training, we first compute the weighted token sum within each response, then average valid responses for the same question, and finally average across questions. For a batch containing $Q$ questions, with $R_q$ valid responses for question $q$, the distillation objective is
\begin{equation}
\mathcal L_{\mathrm{distill}}=
\frac{1}{Q}\sum_{q=1}^{Q}\frac{1}{R_q}\sum_{r=1}^{R_q}
\sum_{t=1}^{T_{qr}}\alpha_{qrt}\ell_{qrt}.
\label{eq:distillation_objective}
\end{equation}

\section{Experiments}
\label{sec:experiments}

\subsection{Experimental Setup}
\label{sec:experimental_setup}

\noindent\textbf{Datasets.}
We use the open-access subset of OmniMedVQA~\cite{hu2024omnimedvqa}, comprising 82,059 medical images and 88,996 visual question--answer pairs.
The pairs cover eight imaging modalities: CT (15,808), MRI (31,878), X-ray (7,916), ultrasound (10,991), dermoscopy (6,679), fundus photography (5,398), OCT (4,646), and microscopy (5,680).
They are also categorized into five question types: anatomy identification (16,448), disease diagnosis (55,387), lesion grading (2,098), modality recognition (11,565), and other biological attributes (3,498).
For each imaging modality or question type, we randomly split the data into 80\% for training and 20\% for testing, train a separate model, and evaluate it on the corresponding test set.

\noindent\textbf{Medical Knowledge Construction.}
We use ChatGPT-5.6 to generate medical knowledge relevant to the training questions and candidate answers, followed by manual review.
We manually rewrite content that contains medical factual errors, is irrelevant to the question, or is incomplete.
The resulting knowledge prompts contain medical descriptions of the candidate answers and, where needed, comparisons among them, and are supplied as additional context to the teacher.

\noindent\textbf{Models and Baselines.}
We use the Qwen3-VL-Instruct family~\cite{bai2025qwen3} to construct three teacher--student configurations: 4B$\rightarrow$2B, 8B$\rightarrow$2B, and 8B$\rightarrow$4B, with 4B$\rightarrow$2B as the primary setting. Tables~\ref{tab:main_modalities} and~\ref{tab:main_question_types} report zero-shot results for general and medical vision-language models, together with student results after SFT~\cite{ouyang2022training}, Vanilla OPD~\cite{agarwal2024policy}, Uni-OPD~\cite{hou2026uni}, VA-OPD~\cite{liu2026visual}, and MedKAD training. Tables~\ref{tab:scaling_modalities} and~\ref{tab:scaling_question_types} further compare Vanilla OPD and MedKAD across the three configurations. The Vanilla OPD teacher receives only the image and question, whereas MedKAD uses teacher predictions under answer-only and answer-plus-medical-knowledge conditions.

\noindent\textbf{Evaluation Protocol.}
We evaluate on the test set before training and every ten training steps, and report the results of the checkpoint with the highest test accuracy. At evaluation time, we sample three responses per question with a maximum response length of 1,024 tokens, temperature 0.7, and top-$p$ 0.95. All training baselines follow the same evaluation frequency and checkpoint selection protocol. We report the mean accuracy and standard deviation across the three sampled responses.

\subsection{Main Results}
\label{sec:main_results}

\subsubsection{Distillation Performance}
\label{sec:distillation_performance}

Table~\ref{tab:main_modalities} presents results across eight imaging modalities under the 4B$\rightarrow$2B configuration. MedKAD raises the 2B student's average accuracy from 71.59\% to 86.15\%, outperforming Vanilla OPD by 11.29 percentage points. It also surpasses the 4B teacher, evaluated with only the image and question, on every modality. By comparison, Vanilla OPD reaches 74.86\% on average, below the teacher's 77.00\%. Among the fine-tuned methods, MedKAD achieves the highest accuracy on every modality and a higher average accuracy than Uni-OPD and VA-OPD.

Table~\ref{tab:main_question_types} shows that MedKAD also outperforms all listed fine-tuning baselines across five medical question types. Except for modality recognition, where baseline accuracy is already near saturation, the other four types improve over Vanilla OPD by approximately ten percentage points or more. The largest gain occurs for other biological attributes. These results show gains across different imaging modalities and question types.

\subsubsection{Different Teacher--Student Scales}
\label{sec:teacher_student_scales}

Tables~\ref{tab:scaling_modalities} and~\ref{tab:scaling_question_types} compare three configurations: 4B$\rightarrow$2B, 8B$\rightarrow$2B, and 8B$\rightarrow$4B. MedKAD outperforms Vanilla OPD in all 39 modality- and question-type comparisons. Its average accuracy across eight modalities reaches 86.15\%, 88.01\%, and 89.96\%, respectively, exceeding the corresponding Vanilla OPD results by more than 11 percentage points in each configuration. The distilled student also surpasses its corresponding teacher's zero-shot performance on every modality.

With the student fixed at 2B, increasing the teacher from 4B to 8B raises MedKAD's average accuracy from 86.15\% to 88.01\%. In the 8B$\rightarrow$4B configuration, Vanilla OPD raises the student's average accuracy only from 77.00\% to 77.23\%, whereas MedKAD reaches 89.96\%. These results show that MedKAD's advantage persists across model scales, including a configuration in which standard OPD yields little improvement.

\subsubsection{Comparison with Larger Models}
\label{sec:larger_model_comparison}

Under the 4B$\rightarrow$2B configuration, the MedKAD-trained 2B student achieves 86.15\% average accuracy across eight modalities, exceeding the 84.55\% of zero-shot Qwen3-VL-32B. It also outperforms the 32B model on all five question types (Tables~\ref{tab:main_modalities} and~\ref{tab:main_question_types}). The student trained under the 8B$\rightarrow$4B configuration reaches 89.96\% and surpasses zero-shot Qwen3-VL-32B on all eight modalities and five question types (Tables~\ref{tab:scaling_modalities} and~\ref{tab:scaling_question_types}). On the evaluated medical visual question answering tasks, knowledge-enhanced distillation enables smaller models to outperform a larger model in the zero-shot setting.

\subsection{Ablation Studies}
\label{sec:ablation_studies}

\begin{table}[!t]
\centering
\captionsetup{skip=2pt}
\caption{Ablation results across five OmniMedVQA categories (4B$\rightarrow$2B).}
\label{tab:ablation_results}
\fontsize{7.2}{8.6}\selectfont
\setlength{\tabcolsep}{2pt}
\renewcommand{\arraystretch}{1.1}
\begin{tabular*}{\columnwidth}{@{}l@{\hspace{2pt}\vrule width 0.4pt\hspace{4pt}\extracolsep{\fill}}rrrrr@{}}
\toprule
\textbf{Ablation} & \textbf{CT} & \textbf{MRI} & \textbf{OCT} & \textbf{Anat.} & \textbf{Lesion} \\
\midrule
Vanilla OPD & 71.89 & 70.33 & 66.79 & 74.23 & 77.78 \\
\midrule
+ Answer hint & 79.40 & 74.56 & 75.33 & 79.11 & 81.67 \\
+ Medical knowledge & \underline{81.11} & \underline{78.44} & \underline{83.11} & \underline{80.22} & \underline{84.22} \\
\midrule
\rowcolor{gapgray}
\textbf{MedKAD (Ours)} & \textbf{85.33} & \textbf{81.60} & \textbf{85.00} & \textbf{85.73} & \textbf{87.50} \\
\bottomrule
\end{tabular*}
\vspace{-5pt}
\end{table}

Table~\ref{tab:ablation_results} compares four settings on CT, MRI, OCT, anatomy identification, and lesion grading under the 4B$\rightarrow$2B configuration. In Vanilla OPD, the teacher receives only the image and question, and all generated positions receive uniform distillation weights. +Answer hint\ additionally provides the ground-truth answer to the teacher, while +Medical knowledge\ further supplies relevant medical knowledge. Both retain uniform weights. Providing the answer improves performance over Vanilla OPD in all five categories. Adding medical knowledge yields further gains of 1.11 to 7.78 percentage points, with the largest gain on OCT. This shows that medical knowledge improves distillation beyond providing the correct answer alone.

MedKAD uses the same answer and knowledge conditions as +Medical knowledge, but assigns additional weight according to positive alignment while retaining uniform baseline supervision. It outperforms +Medical knowledge\ in all five categories by 1.89 to 5.51 percentage points, with the largest gain on anatomy identification. OCT benefits most from adding medical knowledge, whereas anatomy identification benefits most from directional weighting. This suggests that the benefits of knowledge enrichment and supervision weighting vary across tasks. The consistent gains over +Medical knowledge across all five categories suggest that the value of medical knowledge for distillation depends not only on providing it to the teacher, but also on how supervision is weighted along student-generated responses.

\section{Conclusion}
\label{sec:conclusion}

We present MedKAD for on-policy distillation in medical visual question answering. Comparing the same frozen teacher under answer-only and answer-plus-knowledge conditions reveals that medical knowledge affects teacher predictions disproportionately at a subset of positions, but substantial prediction changes need not provide a useful learning direction. Masking experiments further show that positions with high medical-knowledge alignment carry more consequential distillation signals than positions with large prediction shifts. Based on these findings, MedKAD uses positive directional alignment to weight token-level reverse KL while retaining uniform supervision across all generation positions. On OmniMedVQA, MedKAD outperforms standard OPD in all 39 modality- and question-type comparisons across three teacher--student configurations. Ablations across five categories further demonstrate the contributions of medical knowledge enrichment and directional alignment weighting. These results show that providing medical knowledge to the teacher and using it to guide distillation weights improves knowledge transfer for medical visual question answering.

\FloatBarrier

{
    \small
    \bibliographystyle{ieeenat_fullname}
    \bibliography{main}
}

\clearpage
\appendix
\section*{\LARGE\sffamily\bfseries Appendix}

\section{Implementation Details}
\label{sec:supp_implementation}

\noindent\textbf{Training Framework and Models.}
We implement MedKAD using VERL, with vLLM for on-policy response generation and PyTorch Fully Sharded Data Parallel (FSDP) for training. We construct three teacher--student configurations from the Qwen3-VL-Instruct family: 4B$\rightarrow$2B, 8B$\rightarrow$2B, and 8B$\rightarrow$4B. The teacher remains frozen, while all student parameters are updated. The student receives only the medical image and question. Ground-truth answers and relevant medical knowledge serve as additional conditions for the teacher.

\noindent\textbf{Teacher Scoring and Distillation.}
The student first generates responses. The same frozen teacher then computes next-token distributions on identical student-generated prefixes under answer-only and answer-plus-medical-knowledge conditions. Directional alignment uses the token-ID-deduplicated union of the student and knowledge-conditioned teacher top-16 sets, whereas the distillation loss uses only the student's top-16 set. Before computing reverse KL, we separately renormalize the student and knowledge-conditioned teacher probabilities on this common support. We first compute the weighted loss within each response, then average across responses to the same question, and finally average across questions.

\noindent\textbf{Training Configuration.}
Table~\ref{tab:supp_train_hparams} summarizes the training configuration. We train on eight NVIDIA H100 GPUs with 80\,GB memory each. We use AdamW with a learning rate of $3\times10^{-6}$, which remains constant after one warm-up step. Training runs for 400 steps with a batch size of 512 and eight student responses per question. Candidate selection uses $k=16$, the inner-product threshold is $\delta=10^{-6}$, and the mixing coefficient is $\lambda=0.5$. Half of the distillation weight is distributed uniformly across all valid generated positions, and the other half is allocated according to positive alignment scores. If a response has no positively aligned positions, its weights reduce to a uniform distribution.

\begin{table}[htbp]
  \centering
  \captionsetup{skip=2pt}
  \caption{MedKAD training hyperparameters.}
  \label{tab:supp_train_hparams}
  \small
  \begin{tabular}{@{}ll@{}}
    \toprule
    Configuration & Value \\
    \midrule
    Hardware & $8\times$ NVIDIA H100 \\
    GPU memory & 80\,GB per GPU \\
    Training steps & 400 \\
    Training batch size & 512 \\
    Rollouts per question & 8 \\
    Optimizer & AdamW \\
    Learning rate & $3\times10^{-6}$, constant \\
    Warm-up & 20 step \\
    Top-$k$ for candidate selection & 16 \\
    Alignment margin $\delta$ & $10^{-6}$ \\
    Alignment mixing weight $\lambda$ & 0.5 \\
    \bottomrule
  \end{tabular}
\end{table}

\noindent\textbf{Evaluation and Checkpoint Selection.}
We evaluate on the test set before training and every ten training steps, and report the results of the checkpoint with the highest test accuracy. All training baselines follow the same evaluation frequency and checkpoint selection protocol. For evaluation, we sample three responses per question with temperature 0.7, top-$p$ 0.95, and a maximum of 1,024 generated tokens per response. We compute accuracy separately for each of the three samples and report the mean and standard deviation.

\section{Training Prompt Templates}
\label{sec:supp_prompts}

\newtcolorbox{medkadprompt}[1]{
  breakable,
  title={#1},
  colframe=green!45!black,
  colback=green!5!white,
  colbacktitle=green!45!black,
  coltitle=white,
  fonttitle=\bfseries,
  fontupper=\small,
  boxrule=0.9pt,
  arc=2mm
}

The student and the teacher without privileged information receive the base prompt. The answer-conditioned and knowledge-conditioned teachers append their respective instructions before scoring the same student-generated prefixes.

\begin{medkadprompt}{Student and Unprivileged Teacher Prompt}
\textless{}image\textgreater{}

Question: \{question\}

A:\{option\_A\}

B:\{option\_B\}

...

Analyze the image and question before answering. Identify the visual evidence or attributes relevant to this task, and explain why the selected option is supported and the other options are less appropriate. Write a concise but substantive analysis, then finish with exactly one answer letter from (\{valid\_letters\}) in \textless{}answer\textgreater{}...\textless{}/answer\textgreater{}.
\end{medkadprompt}

\begin{medkadprompt}{Answer-Conditioned Teacher Prompt}
[Use the privileged answer (\{gt\}: \{gt\_answer\_text\}) only as a correctness reference. Analyze the image and question, identify the visual evidence or attributes relevant to this task, and explain why the referenced option is supported and the other options are less appropriate. Write several substantive reasoning sentences as ordinary text, then put ONLY the final answer \{gt\} inside \textless{}answer\textgreater{}...\textless{}/answer\textgreater{}. The required ending is \textless{}answer\textgreater{}\{gt\}\textless{}/answer\textgreater{}.]
\end{medkadprompt}

\begin{medkadprompt}{Knowledge-Conditioned Teacher Prompt}
[The following relevant medical knowledge is provided as reference:

\{knowledge\_hint\}

Use the privileged answer (\{gt\}: \{gt\_answer\_text\}) only as a correctness reference. Analyze the image and question with the relevant medical knowledge provided above, identify the visual evidence or attributes relevant to this task, and explain why the referenced option is supported and the other options are less appropriate. Write several substantive reasoning sentences as ordinary text, then put ONLY the final answer \{gt\} inside \textless{}answer\textgreater{}...\textless{}/answer\textgreater{}. The required ending is \textless{}answer\textgreater{}\{gt\}\textless{}/answer\textgreater{}.]
\end{medkadprompt}

\section{Medical Knowledge Examples}
\label{sec:supp_knowledge_examples}
We show one example per imaging modality and one per question type. Each example pairs the original input image and dataset answer with the corresponding English knowledge hint from the local annotations. The hints describe criteria for interpreting the image and comparing answer options. Answers are reproduced from the dataset.

\subsection{Imaging Modalities}

\begin{medkadprompt}{1. CT}
\noindent
\begin{minipage}[c]{0.34\linewidth}
  \centering
  \includegraphics[width=\linewidth,height=34mm,keepaspectratio]{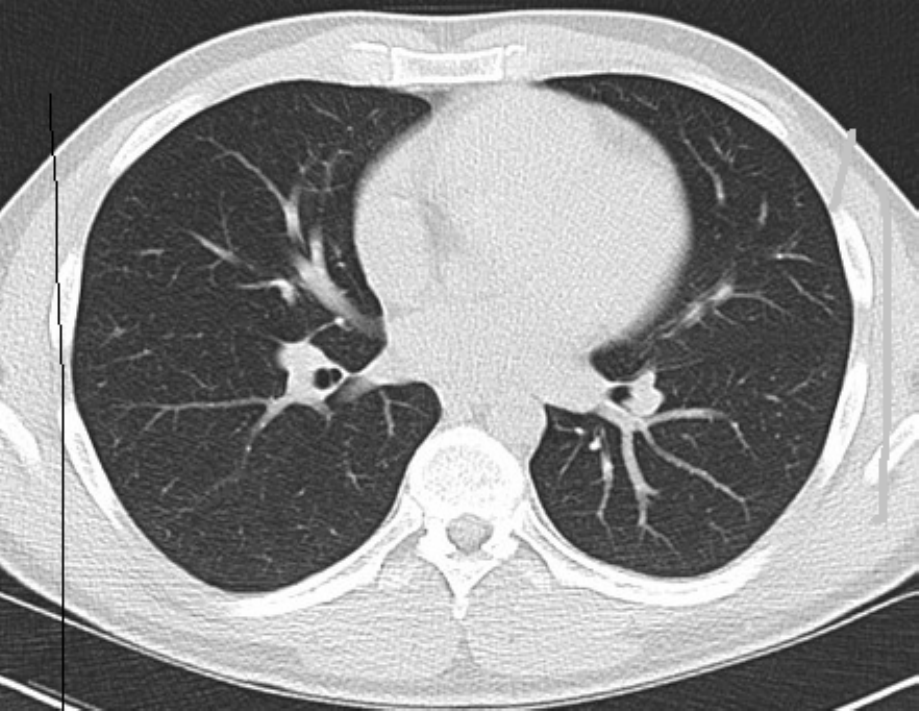}
\end{minipage}\hfill
\begin{minipage}[c]{0.62\linewidth}
  \textbf{Question.} Is this CT image suggestive of a cancerous condition in the patient?\par
  A: No\par
B: Yes.\par
  \textbf{Dataset answer.} A
\end{minipage}

\medskip
\textbf{Medical knowledge supplied to the teacher.}\par
[Medical knowledge for the imaged site]

This is a chest CT image showing the lungs, pleura, and mediastinum, where a malignant tumor may arise. Pulmonary cancer may appear as an enlarging irregular or spiculated nodule or mass, while pleural cancer may cause nodular pleural thickening or effusion. Suspicion increases with interval growth, invasion, airway obstruction, abnormal nodes, or distant lesions; CT findings guide assessment, while pathology establishes tumor type.
\end{medkadprompt}

\begin{medkadprompt}{2. MRI}
\noindent
\begin{minipage}[c]{0.34\linewidth}
  \centering
  \includegraphics[width=\linewidth,height=34mm,keepaspectratio]{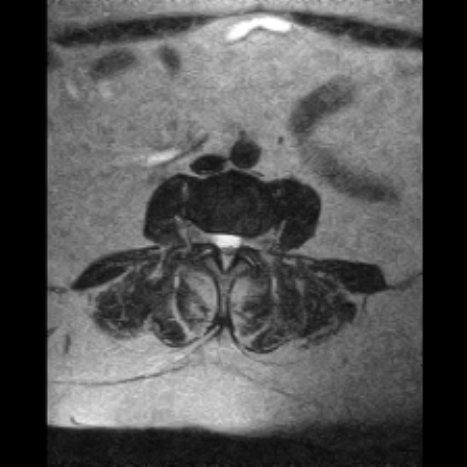}
\end{minipage}\hfill
\begin{minipage}[c]{0.62\linewidth}
  \textbf{Question.} What type of imaging method is used to acquire this image?\par
  A: PET scan\par
B: Bone scan\par
C: Ultrasound\par
D: MRI\par
  \textbf{Dataset answer.} D
\end{minipage}

\medskip
\textbf{Medical knowledge supplied to the teacher.}\par
[Medical knowledge for each option]

- PET scan: PET commonly appears as a low-detail tracer-uptake map with bright hotspots on a dark background, often color-fused with anatomical CT slices.

- Bone scan: A bone scan often shows whole-body front and back skeletal silhouettes, with tracer uptake making bones visible and focal hotspots brighter.

- Ultrasound: A typical B-mode ultrasound frame is a grainy grayscale fan or rectangle with the probe-near surface at the top; fluid is dark and bright interfaces may cast dark acoustic shadows.

- MRI: MRI commonly shows grayscale body slices with detailed soft-tissue layers; signal brightness varies by sequence, while compact cortical bone is usually dark.
\end{medkadprompt}

\begin{medkadprompt}{3. X-ray}
\noindent
\begin{minipage}[c]{0.34\linewidth}
  \centering
  \includegraphics[width=\linewidth,height=34mm,keepaspectratio]{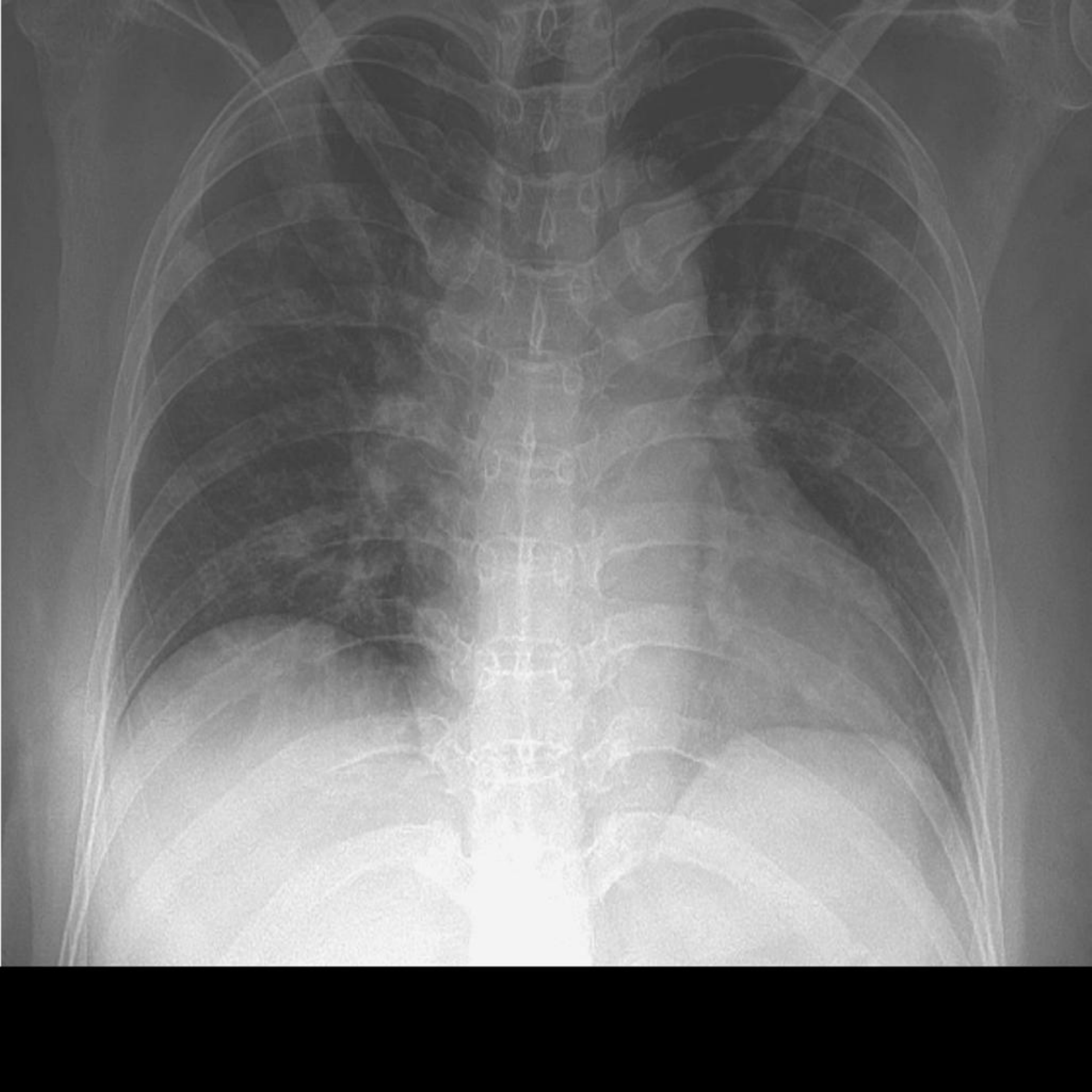}
\end{minipage}\hfill
\begin{minipage}[c]{0.62\linewidth}
  \textbf{Question.} What type of imaging is employed for capturing this picture?\par
  A: X-ray\par
B: CT scan\par
C: Blood test\par
D: EKG\par
  \textbf{Dataset answer.} A
\end{minipage}

\medskip
\textbf{Medical knowledge supplied to the teacher.}\par
[Medical knowledge for each option]

- X-ray: A plain X-ray is a single grayscale projection with overlapping anatomy: dense bone looks white, air looks dark, and depth is not separated into slices.

- CT scan: A typical CT image is a grayscale body slice: cortical bone is very bright, air is black, and organs are separated within a single cross-section.

- Blood test: A blood-test result is usually a table of analyte names, numbers, units, and reference ranges, not a direct image of internal anatomy.

- EKG: An ECG printout shows several labeled traces across a time grid, with repeated sharp QRS spikes and smaller P and T waves.
\end{medkadprompt}

\begin{medkadprompt}{4. Ultrasound}
\noindent
\begin{minipage}[c]{0.34\linewidth}
  \centering
  \includegraphics[width=\linewidth,height=34mm,keepaspectratio]{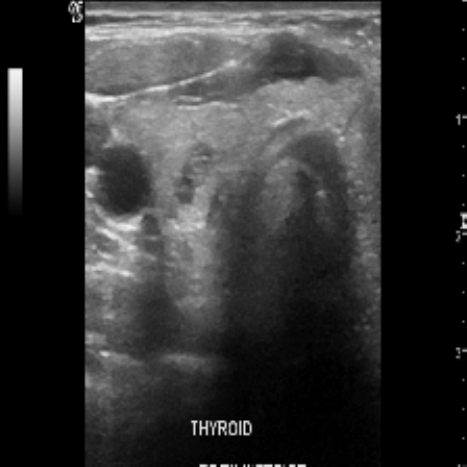}
\end{minipage}\hfill
\begin{minipage}[c]{0.62\linewidth}
  \textbf{Question.} What part is shown in this ultrasound image?\par
  A: Heart\par
B: thyroid\par
C: Muscle\par
D: Spleen\par
  \textbf{Dataset answer.} B
\end{minipage}

\medskip
\textbf{Medical knowledge supplied to the teacher.}\par
[Medical knowledge for each option]

- Heart: Echocardiography displays beating cardiac chambers, valves, wall motion, and blood flow in real time.

- thyroid: The thyroid consists of two vascular neck lobes joined by an isthmus anterior to the trachea; ultrasound assesses its echotexture and any focal nodules.

- Muscle: Skeletal muscle shows hypoechoic fascicles separated by echogenic connective-tissue lines; ultrasound can assess fiber continuity and focal injury.

- Spleen: The spleen is a solid organ in the left upper abdomen beneath the diaphragm, normally with fairly uniform parenchymal echogenicity.
\end{medkadprompt}

\begin{medkadprompt}{5. Dermoscopy}
\noindent
\begin{minipage}[c]{0.34\linewidth}
  \centering
  \includegraphics[width=\linewidth,height=34mm,keepaspectratio]{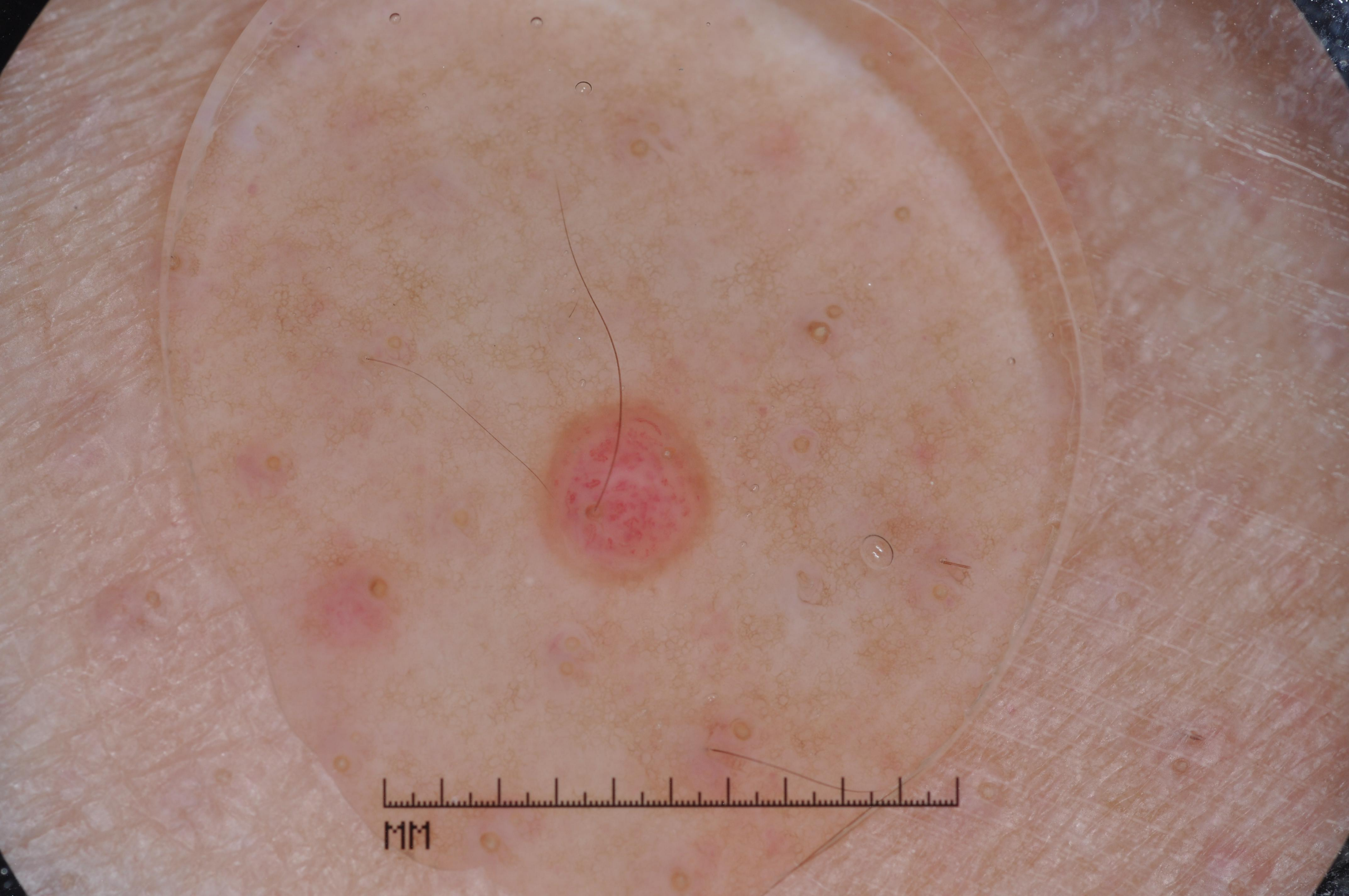}
\end{minipage}\hfill
\begin{minipage}[c]{0.62\linewidth}
  \textbf{Question.} What modality is used to capture this image?\par
  A: X-ray\par
B: Electrocardiogram\par
C: Dermoscopy\par
D: Electroencephalogram\par
  \textbf{Dataset answer.} C
\end{minipage}

\medskip
\textbf{Medical knowledge supplied to the teacher.}\par
[Medical knowledge for each option]

- X-ray: A plain X-ray is a single grayscale projection with overlapping anatomy: dense bone looks white, air looks dark, and depth is not separated into slices.

- Electrocardiogram: An ECG printout shows several labeled traces across a time grid, with repeated sharp QRS spikes and smaller P and T waves.

- Dermoscopy: A dermoscopic picture is a magnified color close-up of a skin lesion, often showing pigment networks, dots, globules, fine vessels, scales, and sometimes hairs.

- Electroencephalogram: An EEG display shows many parallel, labeled time-series traces with irregular rhythmic brain-wave activity, rather than a picture of the brain.
\end{medkadprompt}

\begin{medkadprompt}{6. Fundus Photography}
\noindent
\begin{minipage}[c]{0.34\linewidth}
  \centering
  \includegraphics[width=\linewidth,height=34mm,keepaspectratio]{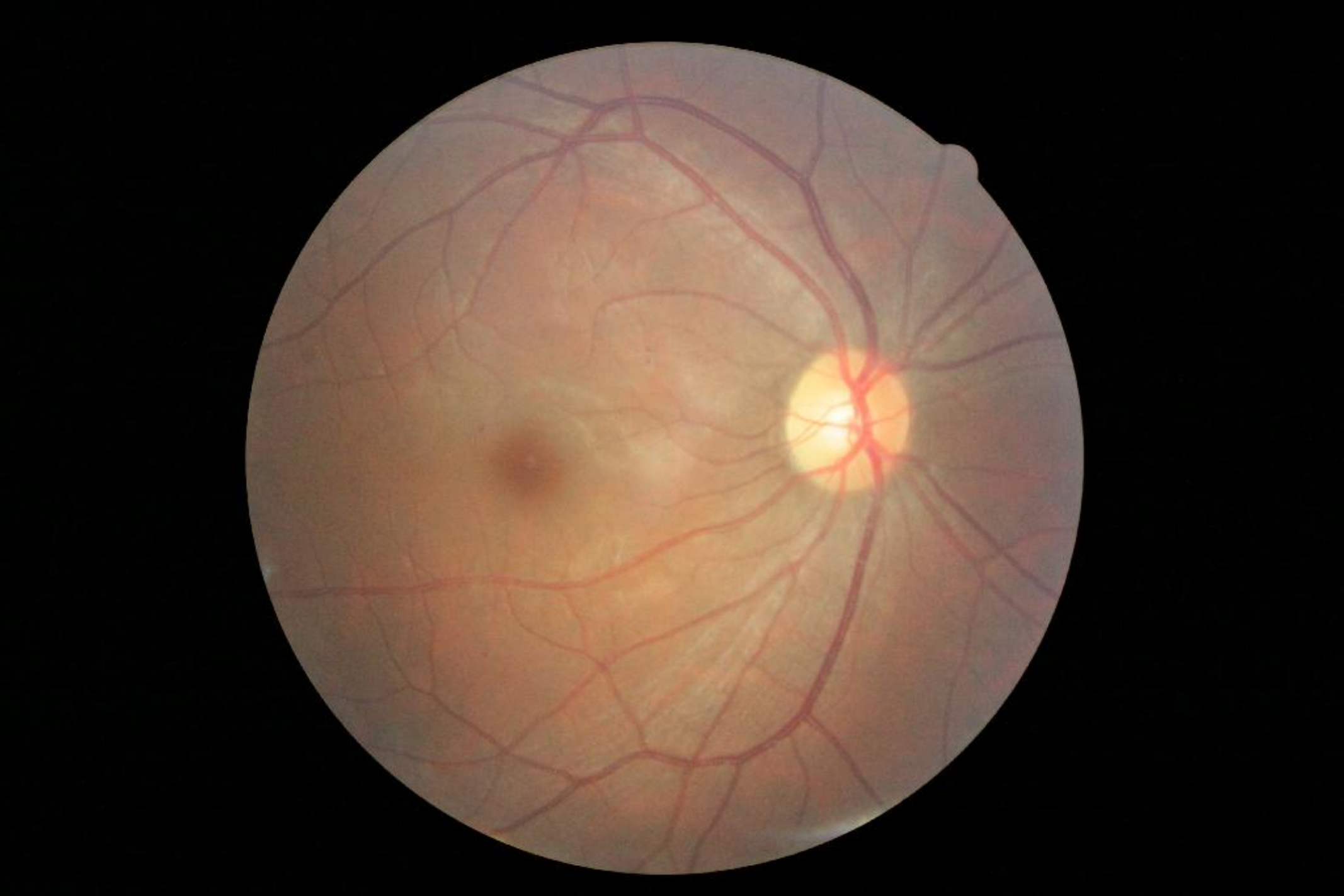}
\end{minipage}\hfill
\begin{minipage}[c]{0.62\linewidth}
  \textbf{Question.} What is the specific abnormality present in this image?\par
  A: Chronic conjunctivitis.\par
B: Mild diabetic retinopathy.\par
C: Acute optic neuritis.\par
D: Advanced cataracts.\par
  \textbf{Dataset answer.} B
\end{minipage}

\medskip
\textbf{Medical knowledge supplied to the teacher.}\par
[Medical knowledge for each option]

- Chronic conjunctivitis.: Chronic conjunctivitis is persistent or recurrent conjunctival irritation and redness, primarily involving the ocular surface rather than the retina.

- Mild diabetic retinopathy.: Mild nonproliferative diabetic retinopathy typically has a few retinal microaneurysms without features meeting higher severity grades.

- Acute optic neuritis.: Acute optic neuritis causes recent visual dysfunction and may produce optic-disc swelling when inflammation reaches the anterior nerve.

- Advanced cataracts.: Advanced cataract is dense lens opacity that may markedly obscure or prevent a usable view of the fundus.
\end{medkadprompt}

\begin{medkadprompt}{7. OCT}
\noindent
\begin{minipage}[c]{0.34\linewidth}
  \centering
  \includegraphics[width=\linewidth,height=34mm,keepaspectratio]{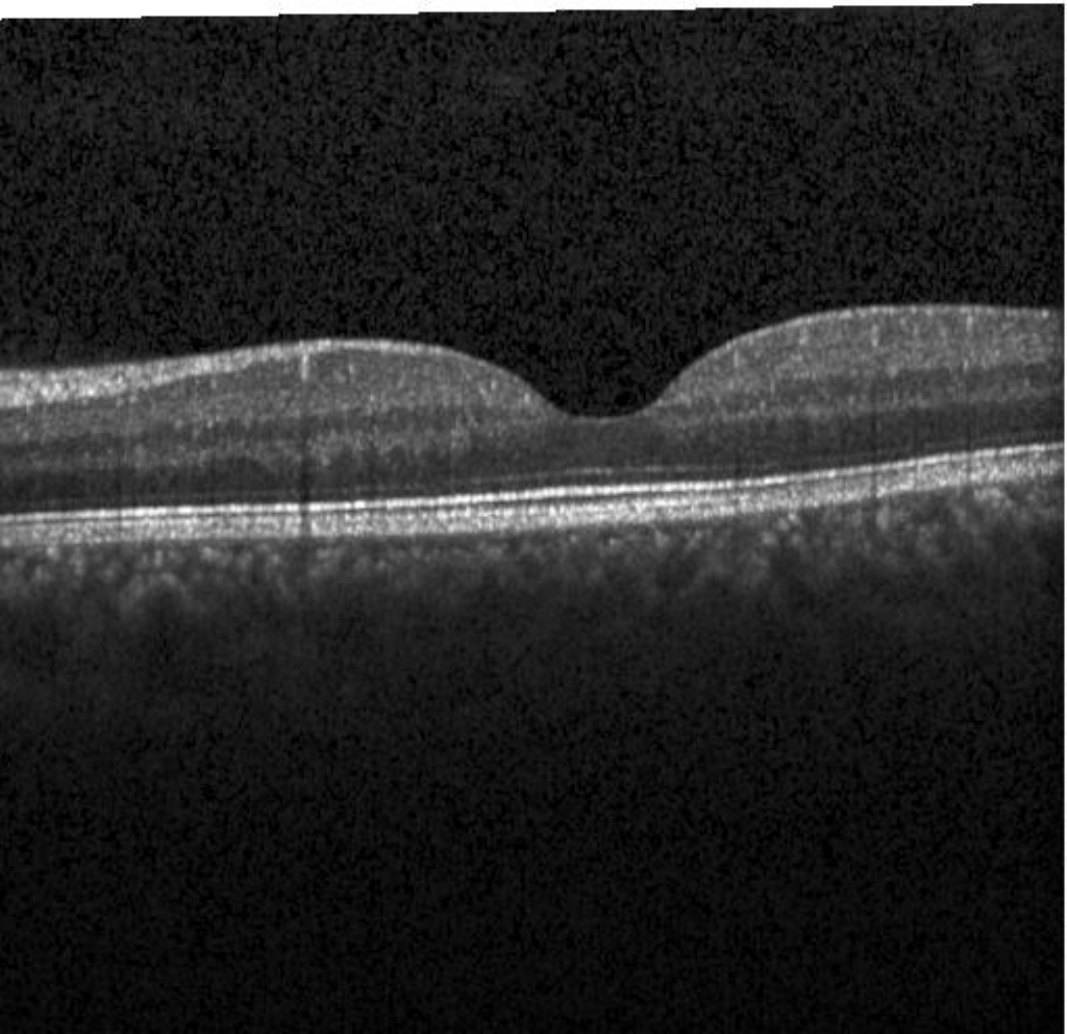}
\end{minipage}\hfill
\begin{minipage}[c]{0.62\linewidth}
  \textbf{Question.} Is there any abnormality present in this oct image?\par
  A: No.\par
B: Yes\par
  \textbf{Dataset answer.} A
\end{minipage}

\medskip
\textbf{Medical knowledge supplied to the teacher.}\par
[OCT abnormality criteria]

Retinal OCT is judged abnormal only when a reproducible structural change is visible, such as altered layer thickness or continuity, intraretinal or subretinal fluid, pathologic elevation, tissue loss, detachment, or a focal defect; signal loss, motion, segmentation error, and limited coverage must first be excluded.
\end{medkadprompt}

\begin{medkadprompt}{8. Microscopy}
\noindent
\begin{minipage}[c]{0.34\linewidth}
  \centering
  \includegraphics[width=\linewidth,height=34mm,keepaspectratio]{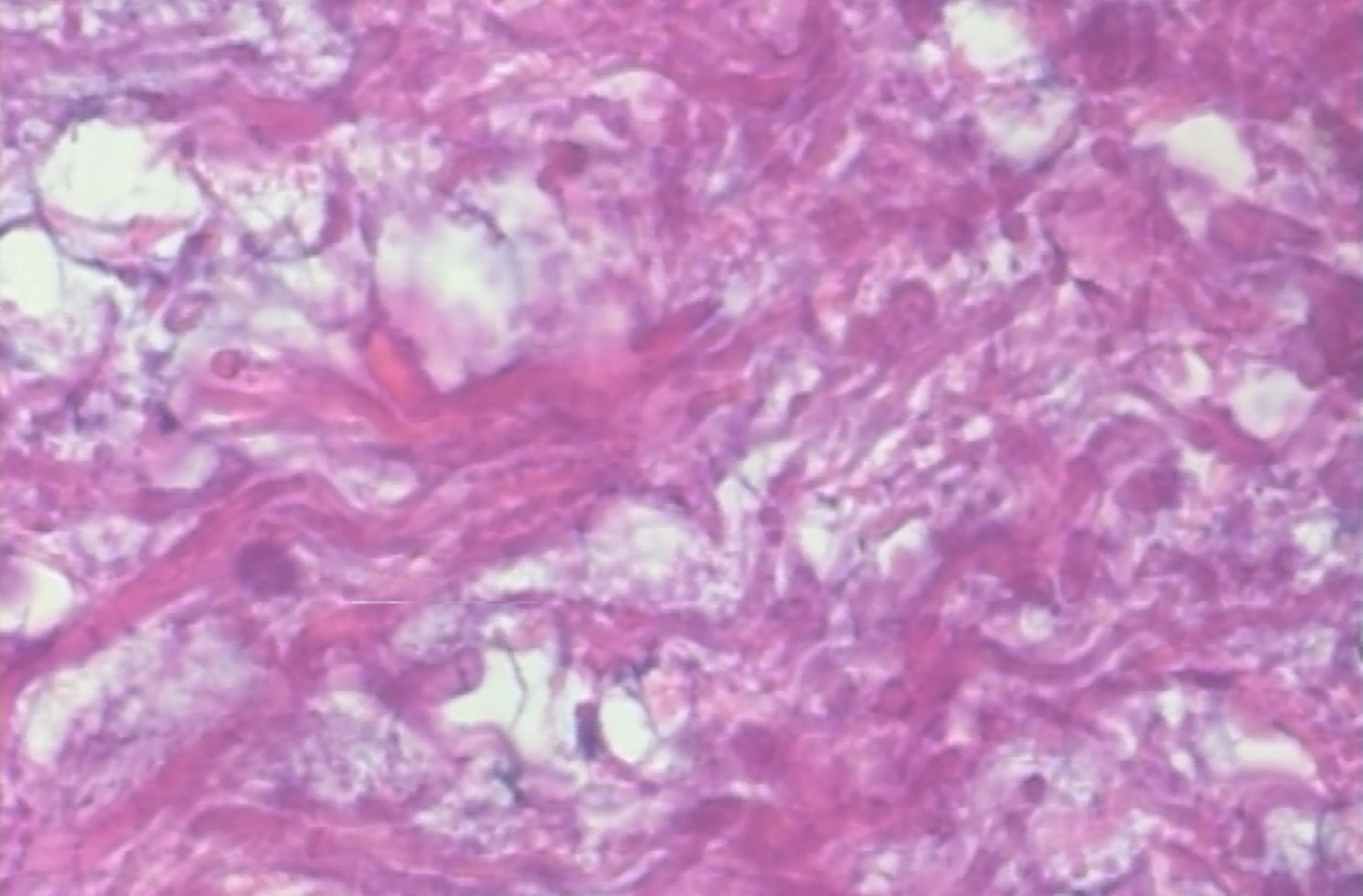}
\end{minipage}\hfill
\begin{minipage}[c]{0.62\linewidth}
  \textbf{Question.} What imaging modality is used to capture this image?\par
  A: Electrocardiogram\par
B: Blood test\par
C: histopathology.\par
D: PET scan\par
  \textbf{Dataset answer.} C
\end{minipage}

\medskip
\textbf{Medical knowledge supplied to the teacher.}\par
[Medical knowledge for each option]

- Electrocardiogram: An ECG printout shows several labeled traces across a time grid, with repeated sharp QRS spikes and smaller P and T waves.

- Blood test: A blood-test result is usually a table of analyte names, numbers, units, and reference ranges, not a direct image of internal anatomy.

- histopathology.: A histopathology image shows a stained tissue section, often pink and purple, with many cell nuclei embedded in recognizable tissue architecture.

- PET scan: PET commonly appears as a low-detail tracer-uptake map with bright hotspots on a dark background, often color-fused with anatomical CT slices.
\end{medkadprompt}

\subsection{Question Types}

\begin{medkadprompt}{9. Anatomy Identification}
\noindent
\begin{minipage}[c]{0.34\linewidth}
  \centering
  \includegraphics[width=\linewidth,height=34mm,keepaspectratio]{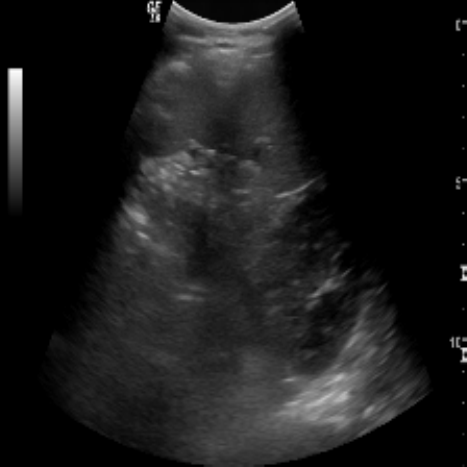}
\end{minipage}\hfill
\begin{minipage}[c]{0.62\linewidth}
  \textbf{Question.} What part is shown in this ultrasound image?\par
  A: Thyroid\par
B: kidney\par
C: Stomach\par
D: Heart\par
  \textbf{Dataset answer.} B
\end{minipage}

\medskip
\textbf{Medical knowledge supplied to the teacher.}\par
[Medical knowledge for each option]

- Thyroid: The thyroid consists of two vascular neck lobes joined by an isthmus anterior to the trachea; ultrasound assesses its echotexture and any focal nodules.

- kidney: A kidney has an outer cortex, echogenic central sinus, and collecting system; hydronephrosis appears as branching fluid-filled dilation of that system.

- Stomach: The stomach is a hollow upper-abdominal organ with a layered wall; gas and ingested contents can obscure parts of it on ultrasound.

- Heart: Echocardiography displays beating cardiac chambers, valves, wall motion, and blood flow in real time.
\end{medkadprompt}

\begin{medkadprompt}{10. Disease Diagnosis}
\noindent
\begin{minipage}[c]{0.34\linewidth}
  \centering
  \includegraphics[width=\linewidth,height=34mm,keepaspectratio]{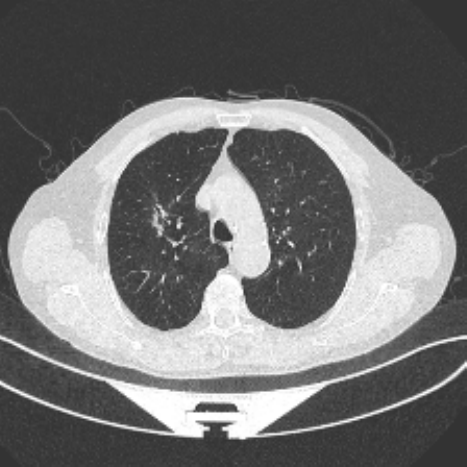}
\end{minipage}\hfill
\begin{minipage}[c]{0.62\linewidth}
  \textbf{Question.} Is there any anomaly or deviation discernible in this picture?\par
  A: Yes.\par
B: No\par
  \textbf{Dataset answer.} B
\end{minipage}

\medskip
\textbf{Medical knowledge supplied to the teacher.}\par
[Medical knowledge for the imaged site]

This is a chest CT image showing the lungs, airways, pleura, and mediastinum. Common findings include pneumonia, pulmonary nodules or masses, emphysema, pleural effusion, and pneumothorax. Pneumonia produces ground-glass opacity or consolidation, a nodule or mass is a focal opacity assessed by its size and margin, emphysema shows low attenuation with reduced vessels, effusion is dependent pleural fluid, and pneumothorax is pleural air outside the lung margin.
\end{medkadprompt}

\begin{medkadprompt}{11. Lesion Grading}
\noindent
\begin{minipage}[c]{0.34\linewidth}
  \centering
  \includegraphics[width=\linewidth,height=34mm,keepaspectratio]{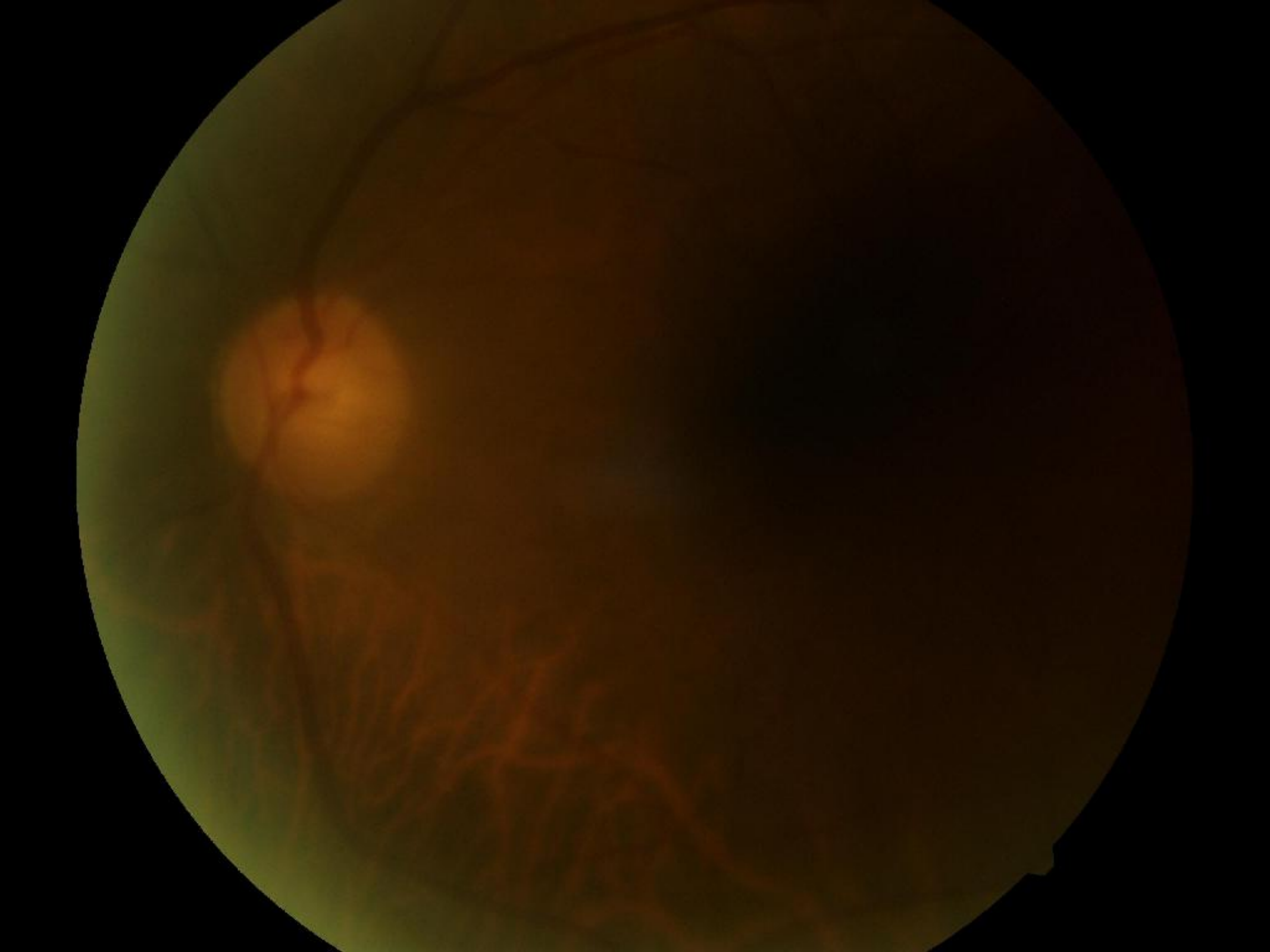}
\end{minipage}\hfill
\begin{minipage}[c]{0.62\linewidth}
  \textbf{Question.} What is the specific abnormality present in this image?\par
  A: Congenital cataracts\par
B: Central retinal vein occlusion\par
C: Conjunctivitis\par
D: No diabetic retinopathy.\par
  \textbf{Dataset answer.} D
\end{minipage}

\medskip
\textbf{Medical knowledge supplied to the teacher.}\par
[Medical knowledge for each option]

- Congenital cataracts: Congenital cataract is lens opacity present at or soon after birth and may partially or completely obscure the retinal view.

- Central retinal vein occlusion: Central retinal vein occlusion can produce widespread retinal hemorrhages, dilated tortuous veins, and optic-disc or macular edema.

- Conjunctivitis: Conjunctivitis inflames the ocular-surface conjunctiva and typically causes redness and discharge rather than a primary retinal lesion.

- No diabetic retinopathy.: No diabetic retinopathy means the visible retina lacks characteristic diabetic microaneurysms, hemorrhages, exudates, and neovascularization.
\end{medkadprompt}

\begin{medkadprompt}{12. Modality Recognition}
\noindent
\begin{minipage}[c]{0.34\linewidth}
  \centering
  \includegraphics[width=\linewidth,height=34mm,keepaspectratio]{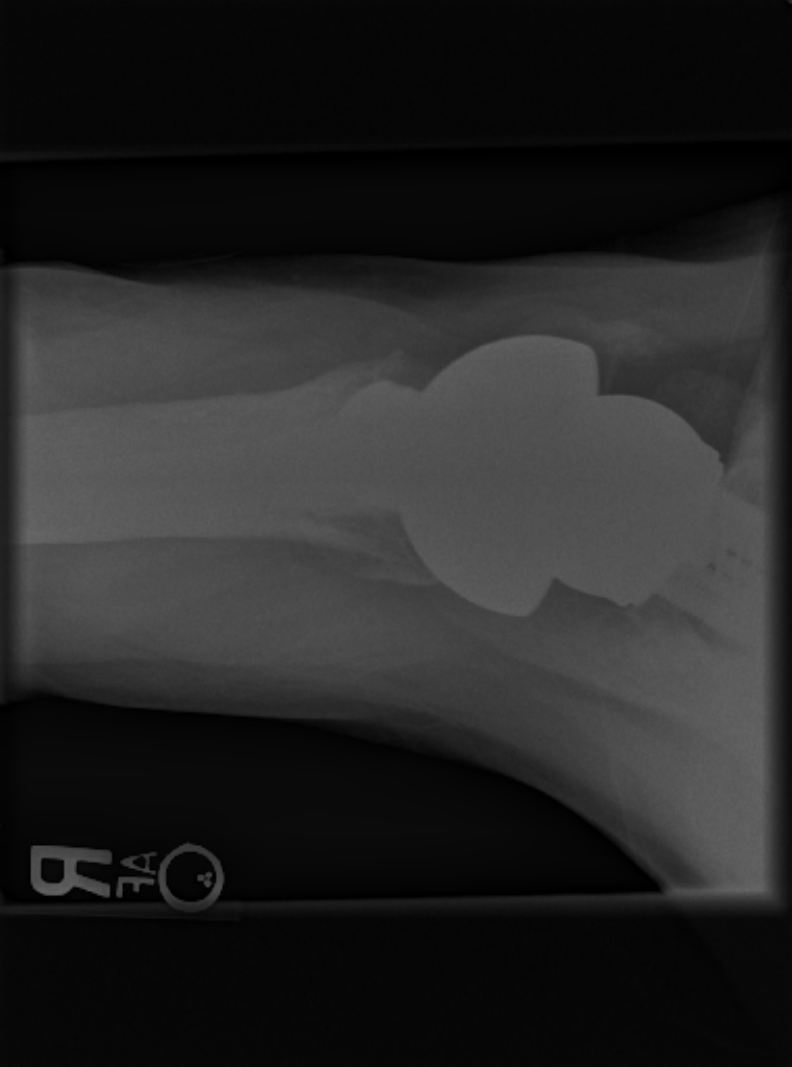}
\end{minipage}\hfill
\begin{minipage}[c]{0.62\linewidth}
  \textbf{Question.} What method is used to obtain this image?\par
  A: X-ray\par
B: Blood test\par
C: PET scan\par
D: MRI\par
  \textbf{Dataset answer.} A
\end{minipage}

\medskip
\textbf{Medical knowledge supplied to the teacher.}\par
[Medical knowledge for each option]

- X-ray: A plain X-ray is a single grayscale projection with overlapping anatomy: dense bone looks white, air looks dark, and depth is not separated into slices.

- Blood test: A blood-test result is usually a table of analyte names, numbers, units, and reference ranges, not a direct image of internal anatomy.

- PET scan: PET commonly appears as a low-detail tracer-uptake map with bright hotspots on a dark background, often color-fused with anatomical CT slices.

- MRI: MRI commonly shows grayscale body slices with detailed soft-tissue layers; signal brightness varies by sequence, while compact cortical bone is usually dark.
\end{medkadprompt}

\begin{medkadprompt}{13. Other Biological Attributes}
\noindent
\begin{minipage}[c]{0.34\linewidth}
  \centering
  \includegraphics[width=\linewidth,height=34mm,keepaspectratio]{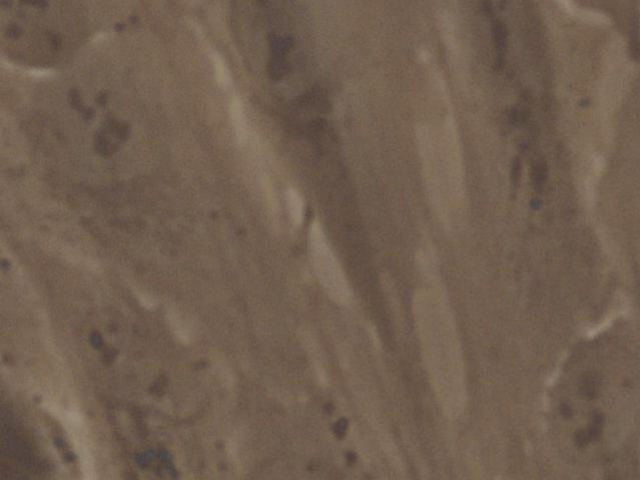}
\end{minipage}\hfill
\begin{minipage}[c]{0.62\linewidth}
  \textbf{Question.} How would you describe the morphology of the cells depicted in this photograph?\par
A: Dendritic cells\par
B: Fusiform cells.\par
C: Rhomboidal cells\par
D: Rectangular cells\par
  \textbf{Dataset answer.} B
\end{minipage}

\medskip
\textbf{Medical knowledge supplied to the teacher.}\par
[Medical knowledge for each option]
- Dendritic cells: Dendritic cells have irregular cell bodies with branching processes; confident identification usually requires tissue context or immunophenotypic markers because morphology overlaps other antigen-presenting cells.
- Fusiform cells.: This morphology is defined as spindle-shaped with tapered ends and a long axis. Judge cell boundaries and population-wide shape rather than a single overlapping or damaged cell.
- Rhomboidal cells: This morphology is defined as a diamond-like quadrilateral with oblique angles. Judge cell boundaries and population-wide shape rather than a single overlapping or damaged cell.
- Rectangular cells: This morphology is defined as four-sided with roughly right-angled corners and unequal adjacent axes. Judge cell boundaries and population-wide shape rather than a single overlapping or damaged cell.

[Cross-option comparison]
Classify morphology from many intact cells using the same axes: aspect ratio, number of sides, tapering, curvature, processes, cohesion, and three-dimensional versus sectioning effects. Do not let one overlapping cell determine the class.
\end{medkadprompt}

\end{document}